\ifdefined\pdfminorversion\pdfminorversion=7\relax\fi
\documentclass[11pt]{article}
\usepackage[a4paper,margin=27mm]{geometry}
\usepackage[T1]{fontenc}
\usepackage{graphicx,needspace,placeins}
\usepackage{lmodern,microtype,amsmath,amssymb,amsthm,mathtools,booktabs,array,enumitem}
\usepackage{algorithm,algpseudocode,xcolor}
\usepackage{setspace}

\graphicspath{{figures/}{arxiv/figures/}}
\usepackage{hyperref}
\hypersetup{hidelinks,pdfauthor={Xiaotian Chang, Qirui Hu, Cyrus Mostajeran}}

\allowdisplaybreaks
\newtheorem{theorem}{Theorem}
\newtheorem{proposition}{Proposition}

\theoremstyle{definition}
\newtheorem{assumption}{Assumption}
\newtheorem{remark}{Remark}
\newcommand{\E}{\mathbb E}
\newcommand{\Prob}{\mathbb P}
\newcommand{\op}{\mathrm{op}}
\newcommand{\dist}{\operatorname{dist}}
\newcommand{\Exp}{\operatorname{Exp}}
\newcommand{\Log}{\operatorname{Log}}
\newcommand{\Hess}{\operatorname{Hess}}

\makeatletter
\renewcommand{\@maketitle}{%
  \begin{center}
    {\LARGE\@title\par}
    \vspace{1em}
    \def\@makefnmark{\@textsuperscript{\normalfont\@thefnmark}}%
    {\large\@author\par}
  \end{center}
}
\makeatother

\title{Sequential inference for Riemannian optimization via stochastic gradient descent}
\author{%
  Xiaotian Chang\thanks{Division of Mathematical Sciences, Nanyang Technological University},
  Qirui Hu\thanks{School of Statistics and Data Science, Shanghai University of Finance and Economics.\newline
    \hspace*{1.8em}Department of Mathematics, Ruhr University Bochum}%
    \thanks{Corresponding author: \href{mailto:huqirui@mail.shufe.edu.cn}{huqirui@mail.shufe.edu.cn}}
  and Cyrus Mostajeran\footnotemark[1]%
}
\date{}

\begin{document}
\maketitle
\begin{abstract}

We construct confidence sequences that cover the minimizer simultaneously at all iterations in Riemannian stochastic gradient descent. With a known directional sub-Gaussian bound, we track the squared error of the last iterate. At unknown scale, a bound on the conditional fourth-moment ratio lets us choose between the last iterate and its intrinsic Polyak-Ruppert average at stopping. On continuing trajectories, the radius at the last iterate is $O\left(\sqrt{\log\log N/N}\right)$ for harmonic steps and $O\left(N^{-\gamma/2}\sqrt{\log N}\right)$ for steps proportional to $i^{-\gamma}$, $1/2<\gamma<1$. For a known noise bound, both leading constants are sharp at the last iterate. With a Lipschitz bound on the Hessian, the radius at the average retains the harmonic rate under both schedules. Symmetric-pair regression (SPR) uses paired gradients to refine a lower bound on the objective Hessian. If the bound is conservative, SPR can reduce the radius. We also show how the radius depends on sectional curvature and holonomy. In regression experiments, our method yielded smaller mean radii at the last iterate than either finite-sample benchmark \cite{aolaritei2026,bonnerjee2026}. In a walking study, we use the confidence balls to compare acceleration variances across directions.

\end{abstract}

\setstretch{1.5}
\section{Introduction}
For manifold-valued data such as positive definite covariance matrices, directions and shapes \cite{arsigny,moakher,mardia,fletcher2004}, the choice of distance matters even for estimating a mean. A Fr\'echet mean minimizes expected squared distance \cite{pennec2006,afsari2011}, and geometry can affect the sampling law of the sample Fr\'echet mean \cite{bhattacharya2003,bhattacharya2005,eltzner2019}. Empirical likelihood gives confidence regions on manifolds \cite{kurisu2026}. Fr\'echet regression describes how the mean varies with covariates \cite{petersen2019,chenmuller2022,iao2025}. Applications include functional connectivity \cite{petersen2019} and diffusion tensors \cite{zhutensor2009}.

Many such estimation problems reduce to minimizing an expected loss. For example, in the walking study of Section~\ref{sec:data}, we minimize mean squared affine-invariant distance to estimate a typical covariance matrix of three acceleration channels. For a principal axis, the loss can be the squared sine of the angle between the axis and an observed direction. Riemannian stochastic gradient descent (RSGD) \cite{bonnabel2013} updates either estimate as observations arrive. The same gradients let us construct confidence balls for the minimizer along the RSGD path. In each problem, we can monitor the radius and stop as soon as it falls below a prescribed tolerance.

Consider a smooth loss on a Riemannian manifold $M$. Our target $\theta$ minimizes the population loss $F\left(x\right)=\E\left\{f\left(x;Y\right)\right\}$ over the region of interest. When differentiation passes through the expectation, the Riemannian gradient $G_i=\nabla_x f\left(x_{i-1};Y_i\right)\in T_{x_{i-1}}M$ from a fresh observation has conditional mean $\nabla F\left(x_{i-1}\right)$. RSGD uses this gradient to take a step along a geodesic,
\[
 x_i=\Exp_{x_{i-1}}\left(-h_iG_i\right),
\]
where the step sizes $h_i$ are prescribed before sampling and $\Exp_x$ maps a tangent step at $x$ to its geodesic endpoint.

Each ordinary RSGD update uses one fresh gradient, as in classical stochastic approximation \cite{robbinsmonro1951}. We can report the last iterate \cite{fabian1968,toulis2017} or smooth its fluctuations by taking a Polyak-Ruppert (PR) average \cite{polyak1992,tripuraneni2018,cai2025quantile,cai2026quantile}. For Euclidean SGD, inference at a prespecified budget can use covariance estimation \cite{chen2020,zhucov2023}, bootstrapping \cite{fang2018} or debiasing \cite{han2024}. Online inference also extends to constant-step averages \cite{li2026sgd}. On manifolds, multiplier bootstraps and self-normalization give fixed-horizon inference along RSGD paths \cite{changbootstrap,changself}.

\begin{figure}[tbp]\centering
\includegraphics[width=\linewidth]{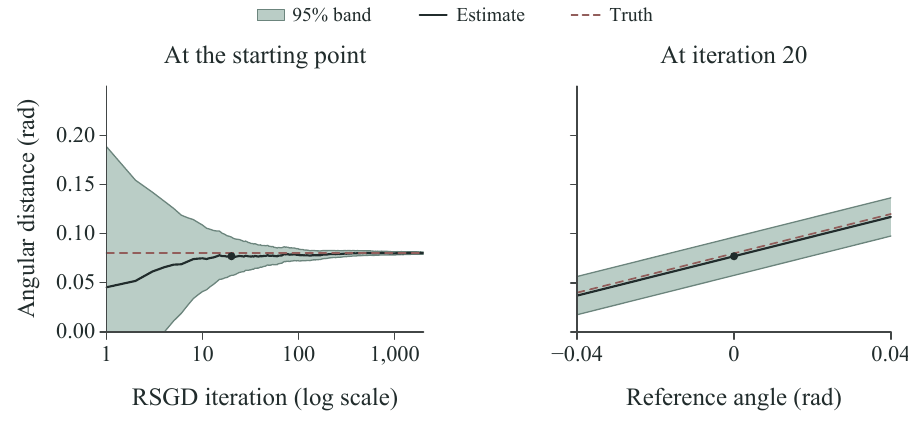}
\caption{Anytime-valid confidence bands along one spherical RSGD path. At left we follow the angular distance from the starting point to the minimizer. At right we use the same confidence ball at iteration 20 to bound the distance to the minimizer from each reference point along a great circle.}\label{fig:spherical-overview}
\end{figure}

If we stop when the radius falls below a prescribed tolerance, the data determine how many gradients we observe. For valid inference at any such time, we construct a nonasymptotic confidence sequence \cite{darling1967,lai1976,howard2021}. For the ball $C\left(N\right)$ after $N$ queries and $0<\alpha<1$, we require
\[
 \Prob\left\{\theta\in C\left(N\right)\text{ for every }N\ge1\right\}\ge 1-\alpha.
\]
The ball at any almost surely finite stopping time then covers $\theta$ with probability at least $1-\alpha$. Figure~\ref{fig:spherical-overview} shows how the radius changes along a spherical RSGD path.

Nonnegative supermartingales yield finite-sample bounds that hold uniformly over time \cite{howard2020,howard2021,ramdas2023}, including bounds for bounded and heavy-tailed means \cite{waudbysmith2024,wang2023}. Time-uniform central limit theory gives asymptotic confidence sequences \cite{waudbyclt2024,cai2026ustat,li2026martingalized}. For Euclidean SGD, Aolaritei et al.\ and Bonnerjee and Ramdas give finite-sample sequential bounds \cite{aolaritei2026,bonnerjee2026}. Xie et al.\ give asymptotic regions for averages under continuous monitoring \cite{xie2024}. On a manifold we can average iterates along geodesics \cite{tripuraneni2018} and transport vectors to estimate the asymptotic covariance of the average online \cite{guan2026}.

Our first contribution is a confidence sequence for the last iterate of ordinary RSGD. With a known directional sub-Gaussian bound, a wide early ball does not inflate the noise bound at the next update. At unknown scale, a bound on the conditional fourth-moment ratio gives joint coverage for the last iterate and its PR average. We can stop as soon as either ball meets the prescribed tolerance and report its center.

Under some mild conditions, we derive that the radius at the last iterate is $O\left(\sqrt{\log\log N/N}\right)$ almost surely on continuing trajectories with harmonic steps. The rate is slower with polynomial steps. With a bound on Hessian variation, the PR radius at unknown scale retains the iterated-logarithm rate under either schedule. With a known noise bound, the leading constants for both schedules are sharp at the last iterate (Proposition~\ref{prop:constants}). In a scalar Gaussian model, even adaptive queries and arbitrary centers cannot uniformly lower the constant for harmonic steps.
At the final inspection in every Euclidean setting studied, our method gave a smaller mean radius at the last iterate than the corresponding finite-sample benchmarks \cite{aolaritei2026,bonnerjee2026}.

Second, we adapt symmetric-pair regression (SPR)~\cite{chang2026} to tighten a conservative lower bound on the eigenvalues of the objective Hessian. We use the average of each gradient pair for the update and the difference to estimate the Hessian. In both noise regimes we account for estimation error before raising the lower bound. On fixed spherical paths with known $u$, SPR recovered much of the precision lost when the initial bound was only about $1/323$ of the analytic lower bound.

Third, we show how sectional curvature and holonomy affect the confidence radius. Sectional curvature controls how much an RSGD step can increase the squared distance to the minimizer. Holonomy describes how a vector can turn under parallel transport around a loop. Copies of the same gradient can therefore partially cancel after transport along different paths. We quantify how much this cancellation inflates the noise term in the radius.

\Needspace{3\baselineskip}
Sections~\ref{sec:method} and~\ref{sec:results} give the construction, coverage guarantees and rates. Sections~\ref{sec:numerics} and~\ref{sec:data} report simulations and the walking study. Appendices~\ref{app:tests}--\ref{app:settings} give the radius calculations and study settings. This version omits the proofs.

\section{Methodology}\label{sec:method}
\subsection{Geometric notation}\label{sec:geometry}

In Euclidean space a step $v$ takes us from $x$ to $x+v$. On a $d$-dimensional Riemannian manifold $M$, we specify the step in the tangent space $T_xM$, a $d$-dimensional vector space with inner product $\langle\cdot,\cdot\rangle_x$ and norm $\|\cdot\|_x$. We omit the subscript when the base point is clear. A geodesic plays the role of a straight line. The exponential map $\Exp_x(v)$ gives the point reached after one unit of time along the geodesic from $x$ with initial velocity $v$. On the unit sphere in $\mathbb R^3$, $T_xM=\{v:x^\top v=0\}$. A step of length $t\ge0$ in a unit direction $v$ follows a great circle,
\[
 \Exp_x(tv)=x\cos t+v\sin t .
\]
We work in a region where a unique shortest geodesic joins each pair $x,y$. The initial velocity $\Log_x y$ needed to reach $y$ in one unit of time plays the role of $y-x$. Its norm $\dist(x,y)$ is the geodesic distance. The confidence ball $\overline B(x,r)$ contains all points at distance at most $r$ from $x$. Moving a fraction $t\in[0,1]$ of the way from $x$ to $y$ gives $\Exp_x(t\Log_x y)$, the analogue of the weighted average $(1-t)x+ty$.

The gradient $\nabla F\left(x\right)$ is the vector in $T_xM$ whose inner product with $v$ gives the derivative of $F\left(\Exp_x\left(tv\right)\right)$ at $t=0$. Even on the sphere, gradients observed at two points generally lie in different planes. To compare them we carry one vector into the other's tangent space by parallel transport $P_{x\to y}$ along the minimizing geodesic (Figure~\ref{fig:triangle-transport}(a)). On a surface, picture an arrow of fixed length making a constant angle with the direction of travel. In any dimension transport preserves lengths and inner products. Yet an arrow carried around a geodesic triangle can return pointing in a different direction (Figure~\ref{fig:triangle-transport}(b)).

Two Hessians enter the construction. The objective Hessian $H(x)=\Hess F(x)$ measures how the gradient changes. Put $v=\Log_x y$ and $\gamma(t)=\Exp_x(tv)$. Transport the gradient at $\gamma(t)$ back to $x$ so that all gradients lie in $T_xM$. Integrating the derivative of this curve gives
\[
 \begin{aligned}
 P_{y\to x}\nabla F\left(y\right)-\nabla F\left(x\right)&=H_{x,y}v,\quad H_{x,y}&=\int_0^1 P_{\gamma\left(t\right)\to x}H\left(\gamma\left(t\right)\right)P_{x\to\gamma\left(t\right)}\,dt .
 \end{aligned}
\]
Thus any common eigenvalue bounds along the geodesic also hold for $H_{x,y}$. At a stationary point $y=\theta$ the formula becomes $\nabla F\left(x\right)=-H_{x,\theta}\Log_x\theta$. This identity lets us quantify the contraction toward $\theta$ at each step.

To track the error after that step, we use the Hessian of $y\mapsto\dist\left(y,\vartheta\right)^2/2$ for a fixed candidate $\vartheta$. Its gradient is $-\Log_y\vartheta$. In Euclidean space its Hessian is the identity. More generally, if this Hessian is bounded above by $\kappa I$ along the step, the Riemannian Taylor inequality gives
\[
 \frac{\dist\left(\Exp_x v,\vartheta\right)^2}{2}
 \le \frac{\dist\left(x,\vartheta\right)^2}{2}
       -\langle\Log_x\vartheta,v\rangle+\frac{\kappa}{2}\|v\|^2 .
\]
The choice of $\kappa$ depends on the local geometry. Consider two short steps of length $t$ from $x$ in perpendicular unit directions $X,Y$. In Euclidean space the endpoints are $\sqrt{2}\,t$ apart. The sectional curvature $\operatorname{sec}(X,Y)$ measures the local departure from this rule. For sufficiently small $t$, positive curvature brings the endpoints closer together and negative curvature puts them farther apart. On the unit sphere this curvature is $1$. In general it can vary with $x$ and the plane spanned by $X,Y$~\cite[Chapter~8]{lee2018}.
A lower bound on sectional curvature limits the growth of squared distance. For $\operatorname{sec}\ge-a^2$ and distances at most $D$, one may take $\kappa=aD\coth(aD)$, with value one at $aD=0$ \cite{zhang2016}.

\subsection{Model and assumptions}\label{sec:model}\label{sec:reporting-centers}

We estimate the stationary point $\theta$ of a twice continuously differentiable population loss $F$. At query $j$ the algorithm chooses a point $q_j$ using the preceding history and observes a stochastic gradient $G_j$. Write $\E_{j-1}$ for conditional expectation given that history. Our observation model is
\[
 G_j=\nabla F\left(q_j\right)+\xi_j,\qquad \xi_j\in T_{q_j}M,\qquad \E_{j-1}\xi_j=0.
\]
For a sample loss we observe $G_j=\nabla_x f\left(q_j;Y_j\right)$. Both $\nabla F\left(q_j\right)$ and $\xi_j$ are unobserved. The index $j$ counts gradient queries and $i$ counts updates. In ordinary RSGD one query at $q_i=x_{i-1}$ gives the update $x_i=\Exp_{x_{i-1}}\left(-h_iG_i\right)$. Both algorithms below use this single gradient per update. Reporting the PR average requires no additional query. Only the SPR construction in Section~\ref{sec:local-curvature} uses two queries, numbered $2i-1$ and $2i$, for update $i$.

We start at $o$ with a known ball $C_0=\overline B\left(o,D_0\right)$ containing $\theta$. By default we check queries, update paths and averaging paths in $C_0$. A larger execution ball $\overline B\left(o,R_{\rm dom}\right)$ is also permissible if the same geometric and objective conditions hold there. The distance from an accepted point to any candidate in $C_0$ is then at most $D=R_{\rm dom}+D_0$, with $D=2D_0$ in the default case.

When we accumulate noise across queries, we transport each error to $T_oM$ and write $\widetilde\xi_j=P_{q_j\to o}\xi_j$. Because the query point is fixed before the response, transport preserves the norm and the transported error still has conditional mean zero.

\Needspace{7\baselineskip}
\begin{assumption}[Local regularity]\label{as:domain}\leavevmode
\begin{enumerate}[label=(\alph*),leftmargin=*,nosep]
\item The manifold and its Riemannian metric are $C^\infty$. The execution ball lies compactly inside a strongly convex normal domain. On geodesics from accepted centers to $\theta$, $H\succeq\mu I$ for some $\mu>0$. Along accepted update paths,
\[
 \Hess_y\left\{\dist\left(y,\vartheta\right)^2/2\right\}\preceq\kappa I
 \quad\left(\vartheta\in C_0\right)
\]
for some finite $\kappa\ge1$.
\item For some finite $L\ge\mu$, $\mu I\preceq H\left(x\right)\preceq LI$. This bound holds on the geodesics joining queries, reporting centers and $\theta$, and on their convex hull in Euclidean space.
\item On the same region the Hessian satisfies
\[
 \|P_{y\to x}H\left(y\right)P_{x\to y}-H\left(x\right)\|_{\op}\le L_H\dist\left(x,y\right)
\]
for some finite $L_H\ge0$.
\end{enumerate}
\end{assumption}
Tripuraneni et al.\ \cite{tripuraneni2018} also study conditionally unbiased gradients in a compact neighborhood and control Hessian variation relative to the minimizer. For a $C^3$ loss with positive definite Hessian at $\theta$, both eigenvalue bounds hold on a sufficiently small convex ball about $\theta$. On its closure the covariant derivative of $H$ is bounded, giving the pairwise Lipschitz bound in \cite{agarwal2021}.

Part (a) suffices to track the distance at the last iterate with known noise bound. Part (b) controls the change in the population gradient between a query and a reporting center. Part (c) lets us approximate the integrated Hessian by its value at the starting point. At fraction $t$ of the path the two Hessians differ by at most $L_H t\dist\left(x,y\right)$ after transport. Integrating gives $\|H_{x,y}-H\left(x\right)\|_{\op}\le L_H\dist\left(x,y\right)/2$.

Coverage allows prescribed steps that pass the checks below. For the width analysis we consider harmonic steps, as in Zhang and Sra \cite{zhang2016}, and polynomial steps of the order used for Riemannian averaging by Tripuraneni et al. \cite{tripuraneni2018}.

\Needspace{4\baselineskip}
\begin{assumption}\label{as:steps}
For all sufficiently large $i$, the base steps follow one of two schedules with fixed parameters,
\[
 h_i=\frac{1}{\mu\left(i+n_0\right)},\quad n_0\ge2,
 \qquad\text{or}\qquad
 h_i=h_0 i^{-\gamma},\quad h_0>0,\quad 1/2<\gamma<1.
\]
\end{assumption}

\begin{assumption}[Sub-Gaussian projections]\label{as:proxy}
For some finite $u>0$, at each query $j$ and for every $a\in T_{q_j}M$ chosen before the response,
\[
 \E_{j-1}\exp\langle a,\xi_j\rangle\le\exp\left\{u\|a\|^2/2\right\}.
\]
\end{assumption}
Before sampling, the known-$u$ procedure requires a common bound $u$ on the conditional sub-Gaussian variance parameter of every unit projection. At unknown scale, we bound the fourth moment of $\|\xi_j\|$ relative to the square of its second moment.

\begin{assumption}[Fourth-moment ratio]\label{as:shape}
At every query $j$, $\E_{j-1}\|\xi_j\|^4\le K\left(\E_{j-1}\|\xi_j\|^2\right)^2<\infty$ almost surely for a common constant $1\le K<\infty$.
\end{assumption}
For i.i.d.\ scalar errors, Catoni~\cite{catoni2012} uses this kurtosis bound to estimate the variance. The conditional bound is invariant to rescaling and allows skewed, anisotropic or occasionally zero noise with varying covariance. For conditionally Gaussian errors with nonzero covariance $\Sigma$, the ratio is $1+2\operatorname{tr}\left(\Sigma^2\right)/\left(\operatorname{tr}\Sigma\right)^2$. Thus $K=3$ suffices for every Gaussian covariance, with equality for rank-one covariance.

The same $K=3$ allows polynomial tails. For example, take a symmetric Pareto error $\xi$ with $\Pr(|\xi|>t)=t^{-5}$ for $t\ge1$. Since $\E\xi^2=5/3$ and $\E\xi^4=5$, the ratio is $9/5<3$. Yet $\E e^{\lambda\xi}=\infty$ for $\lambda\ne0$, ruling out sub-Gaussian and sub-Gamma bounds.

At unknown scale we supply a valid upper bound $K$ before sampling to compute the radii in Section~\ref{sec:pr}. The uniform second-moment bound in Section~\ref{sec:stepsizes} is needed only for the rates. Table~\ref{tab:rates} lists the numerical inputs and the resulting rates.

\begin{table}[htbp]\centering\small
\caption{Ordinary RSGD on continuing trajectories under the width conditions of Section~\ref{sec:stepsizes}. The rates are almost sure upper bounds after $N$ queries. Inputs are in addition to the initial ball, step schedule and risk level.}\label{tab:rates}
\setlength{\tabcolsep}{4pt}
\begin{tabular}{@{}lcccc@{}}\toprule
 & \multicolumn{2}{c}{Bounds supplied} & \multicolumn{2}{c}{Order of the reported radius}\\
\cmidrule(lr){2-3}\cmidrule(l){4-5}
Center and noise & Coverage & Extra for rate & Harmonic steps & Polynomial steps\\\midrule
Last iterate, known $u$ & $\mu,\kappa,u$ & None & $\sqrt{\log\log N/N}$ & $N^{-\gamma/2}\sqrt{\log N}$\\
Last iterate, unknown scale & $\mu,L,K$ & None & $\sqrt{\log\log N/N}$ & $N^{-\gamma/2}\sqrt{\log N}$\\
PR average, unknown scale & $\mu,L,K$ & $L_H$ (polynomial) & $\sqrt{\log\log N/N}$ & $\sqrt{\log\log N/N}$\\\bottomrule
\end{tabular}
\end{table}

Only the PR rate for polynomial steps in Table~\ref{tab:rates} requires $L_H$.

Bonnerjee and Ramdas (BR) \cite[Table~1]{bonnerjee2026} compare sequential guarantees across algorithms. Table~\ref{tab:literature-scope} groups the required bounds by reporting center and uses common notation. For instance, the directional sub-Gaussian proxy denoted by $\sigma^2$ in Aolaritei et al.\ \cite[Assumption~1.3]{aolaritei2026} appears as $u$ in the table. Both BR comparisons at the last iterate use a restricted secant inequality with constant $\mu$, which requires gradient growth only in the direction of the minimizer. Given $u$ and an initial distance bound, we apply BR's normal-mixture boundary to their squared-distance recursion \cite[Eq.~(11), Lemma~2.1 and Corollary~2.4(i)]{bonnerjee2026}. With unknown $u$, their betting bound uses a known upper bound $G$ on stochastic gradient norms \cite[Proposition~1]{bonnerjee2026}. Our unknown-scale bound uses local Hessian bounds and Assumption~\ref{as:shape}. This permits unbounded gradients, while bounded noise with rare nonzero values can require arbitrarily large $K$.

\begin{table}[htbp]\centering\footnotesize
\caption{Inputs by method and center. A check marks a supplied bound. Our rows refer to ordinary RSGD. The two rows for unknown scale include the bound $L_H$ used at both centers in Section~\ref{sec:unknown-exp}. In Euclidean space $\kappa=1$.}\label{tab:literature-scope}
\setlength{\tabcolsep}{4pt}
\renewcommand{\arraystretch}{1.05}
\begin{tabular*}{\linewidth}{@{\extracolsep{\fill}}lcccccccl@{}}\toprule
 & \multicolumn{3}{c}{Objective} & \multicolumn{3}{c}{Noise} & \multicolumn{2}{c@{}}{Geometry}\\
\cmidrule(lr){2-4}\cmidrule(lr){5-7}\cmidrule(l){8-9}
Result & $\mu$ & $L$ & $L_H$ & $u$ & $G$ & $K$ & $\kappa$ & Metric\\\midrule
\multicolumn{9}{@{}l}{Last iterate}\\
Aolaritei et al.\ \cite{aolaritei2026} & $\checkmark$ & -- & -- & $\checkmark$ & -- & -- & $1$ & Euclidean\\
BR, known $u$ & $\checkmark$ & -- & -- & $\checkmark$ & -- & -- & $1$ & Euclidean\\
BR, unknown scale & $\checkmark$ & -- & -- & -- & $\checkmark$ & -- & $1$ & Euclidean\\
This paper, known $u$ & $\checkmark$ & -- & -- & $\checkmark$ & -- & -- & $\checkmark$ & Riemannian\\
This paper, unknown scale & $\checkmark$ & $\checkmark$ & $\checkmark$ & -- & -- & $\checkmark$ & -- & Riemannian\\
\addlinespace[3pt]
\multicolumn{9}{@{}l}{PR average}\\
BR, Thm.~3.1 & $\checkmark$ & $\checkmark$ & $\checkmark$ & -- & $\checkmark$ & -- & $1$ & Euclidean\\
Xie et al.\ \cite{xie2024} (asymptotic) & -- & -- & -- & -- & -- & -- & $1$ & Euclidean\\
This paper, unknown scale & $\checkmark$ & $\checkmark$ & $\checkmark$ & -- & -- & $\checkmark$ & -- & Riemannian\\
\bottomrule\end{tabular*}
\end{table}

\Needspace{6\baselineskip}
\subsection[Last iterate with known u]{Last iterate with known $u$}\label{sec:ordinary-last}

Join $x_{i-1}$ and $x_i$ to $\theta$. The lengths of these two sides are the errors before and after the update. Write $Z_i=\dist(x_i,\theta)^2$ and $v_i=\Log_{x_{i-1}}\theta$, so $\|v_i\|^2=Z_{i-1}$. For each accepted step $-h_i G_i$, Assumption~\ref{as:domain}(a) and the Riemannian Taylor inequality of Section~\ref{sec:geometry} give
\[
 Z_i\le Z_{i-1}+2h_i\langle v_i,G_i\rangle+\Gamma_i,
 \qquad \Gamma_i=\kappa h_i^2\|G_i\|^2 .
\]
The observed step determines $\Gamma_i$. We split $G_i=\nabla F(x_{i-1})+\xi_i$ and use the lower bound on the objective Hessian to obtain
\[
 \langle v_i,\nabla F\left(x_{i-1}\right)\rangle
 =-\langle v_i,H_{x_{i-1},\theta}v_i\rangle\le-\mu Z_{i-1}.
\]
The population gradient thus reduces the coefficient of $Z_{i-1}$ from one to $1-2\mu h_i$.

\Needspace{4\baselineskip}
Combining the two bounds gives the distance inequality
\begin{equation}\label{eq:distance}
 Z_i\le
 {\underbrace{(1-2\mu h_i)Z_{i-1}}_{\text{contraction term}}}
 +{\underbrace{2h_i\langle v_i,\xi_i\rangle}_{\text{noise term}}}
 +\Gamma_i .
\end{equation}

For fixed $\theta$, the past determines the unobserved vector $v_i$. To control the noise term in \eqref{eq:distance}, we apply Assumption~\ref{as:proxy} with $a=2sh_iv_i$ for any slope $s>0$ chosen before the query. The identity $\|v_i\|^2=Z_{i-1}$ then gives
\[
 \E_{i-1}\exp\left\{2sh_i\langle v_i,\xi_i\rangle\right\}
 \le \exp\left\{2us^2h_i^2 Z_{i-1}\right\}.
\]
Replacing $Z_{i-1}$ on the right by a previous squared radius $r^2$ adds $2us^2h_i^2\left(r^2-Z_{i-1}\right)$ to the exponent whenever that ball covers. Early in the run the ball may still be wide even if the iterate has come close to $\theta$.

To avoid this extra term, we choose a new slope at each step so that the intermediate squared distances cancel on summation. On each accepted step, we multiply the distance inequality \eqref{eq:distance} by $s_i$ and subtract the observable term $s_i\Gamma_i$. Adding and subtracting the log moment bound gives
\[
 \begin{aligned}
 s_i Z_i-s_i\Gamma_i
 &\le (1-2\mu h_i)s_i Z_{i-1}+2s_i h_i\langle v_i,\xi_i\rangle\\
 &= {\underbrace{\big[(1-2\mu h_i)s_i+2u s_i^2h_i^2\big]}_{\text{set equal to }s_{i-1}}} Z_{i-1}
  +{\underbrace{\big[2s_i h_i\langle v_i,\xi_i\rangle-2u s_i^2h_i^2 Z_{i-1}\big]}_{\text{logarithm of a supermartingale factor}}}.
 \end{aligned}
\]
The term $s_{i-1}Z_{i-1}$ on the left at step $i-1$ cancels if it reappears on the right at step $i$. Since the contraction term and the log moment bound share the factor $Z_{i-1}$, we can set the first bracket equal to $s_{i-1}$ without knowing the distance. Fix $s_0>0$. Before query $i$, we take $s_i$ to be the unique positive root of
\begin{equation}
 {\underbrace{(1-2\mu h_i)s_i}_{\text{from contraction}}}
 +{\underbrace{2u h_i^2s_i^2}_{\text{from the moment bound}}}
 =s_{i-1}.
 \label{eq:ordinary-slope}
\end{equation}

Using \eqref{eq:ordinary-slope}, we move $s_{j-1}Z_{j-1}$ to the left at step $j$. Each intermediate $s_jZ_j$ then cancels with $-s_jZ_j$ from the next step. Summing through accepted update $i=N$ gives
\[
 \underbrace{(s_1Z_1-s_0Z_0)+(s_2Z_2-s_1Z_1)+\cdots+(s_iZ_i-s_{i-1}Z_{i-1})}_{s_iZ_i-s_0Z_0}
 \le \sum_{j=1}^i s_j\Gamma_j+\log P_N .
\]
Here $\log P_N$ is the sum over the $N$ queries of the second bracket in the derivation of \eqref{eq:ordinary-slope}.

\Needspace{8\baselineskip}
By the moment bound, each factor in $P_N$ has conditional mean at most one. Every query contributes to $P_N$, even if we reject the step. We use \eqref{eq:distance} only on accepted steps.

\Needspace{6\baselineskip}
\begin{proposition}\label{prop:known}
Under Assumptions~\ref{as:domain}(a) and~\ref{as:proxy}, let $s_i$ solve \eqref{eq:ordinary-slope}. The process with $P_0=1$ and
\[
 P_N=\prod_{\substack{1\le i\le N\\ \text{query }i\text{ issued}}}
 \exp\!\left\{2s_i h_i\langle v_i,\xi_i\rangle-2u s_i^2h_i^2 Z_{i-1}\right\},\qquad N\ge1,
\]
is a nonnegative supermartingale in the gradient query count.
\end{proposition}

Since $Z_0\le D_0^2$, we obtain $s_iZ_i\le A_i+\log P_N$, where $A_i=s_0D_0^2+\sum_{j=1}^i s_j\Gamma_j$ is observable. By Ville's inequality, with probability at least $1-\alpha$,
\[
 Z_i\le\frac{A_i+\log\left(1/\alpha\right)}{s_i}
 \qquad\text{at every accepted update }i.
\]
Small slopes increase the term $\log\left(1/\alpha\right)/s_i$. Larger slopes give more weight to the observed squared steps in $A_i$. The initial slope that gives the smallest radius can therefore change from one inspection to the next.

Before sampling we choose initial slopes $s_{0,\ell}>0$ and weights $\omega_\ell>0$ summing to one. Each initial slope gives a process $P_{N,\ell}$ as in Proposition~\ref{prop:known}. The weighted sum $\sum_\ell\omega_\ell P_{N,\ell}$ is a nonnegative supermartingale starting at one. At an accepted update it dominates the following observable score evaluated at $t=Z_i$,
\[
 \sum_\ell\omega_\ell\exp\left(s_{i,\ell}t-A_{i,\ell}\right).
\]
Let $t$ be the squared distance at which this increasing score reaches $1/\alpha$. By Ville's inequality, the balls $\overline B(x_i,\sqrt t)$ already cover $\theta$ at all accepted updates with probability at least $1-\alpha$. Each term alone gives an upper bound on the root,
\[
 t\le\frac{A_{i,\ell}+\log\left(1/\alpha\right)+\log\left(1/\omega_\ell\right)}{s_{i,\ell}}
 \qquad\text{for every included index }\ell.
\]

Earlier balls can reduce this radius. In both algorithms we store their centers and radii in $\mathcal H$, initially just $\left(o,D_0\right)$, and set
\[
 \widehat R\left(z\right)=\min_{\left(p,r\right)\in\mathcal H}\left\{r+\dist\left(p,z\right)\right\}.
\]
By the triangle inequality, each stored ball gives a radius at the new center $z$. At $x_i$ we therefore take $R=\min\{\sqrt t,\widehat R(x_i)\}$.

At each accepted update we check whether the gradient directions let us shrink $R$. If $\vartheta\in C_0$ is the minimizer, the argument for the contraction term in \eqref{eq:distance} gives
\[
 \E_{j-1}\langle\Log_{x_{j-1}}\vartheta,G_j\rangle
 \le-\mu\dist\left(x_{j-1},\vartheta\right)^2.
\]
Thus, whenever $x_{j-1}\ne\vartheta$, the step $-h_jG_j$ has a positive component toward $\vartheta$ on average. Repeated steps away from $\vartheta$ give evidence against it. We combine these gradient projections with the slope score in one anytime-valid test at level $\alpha$ (Appendix~\ref{app:tests}). The radius shrinks to $T_i(R)=r<R$ only if the test rules out every candidate in the outer shell $r<\dist(x_i,\vartheta)\le R$. Otherwise $T_i(R)=R$.

Count each response in $N$. Check the path before each step. On failure, retain the last valid ball thereafter. Use exact arithmetic or certified enclosures. If $D_0=0$, return $\{o\}$.

\begin{algorithm}[htbp]
\caption{Last iterate with known $u$}\label{alg:ordinary-last}
\begin{algorithmic}[1]\small
\Require $o,D_0,\mu,\kappa,u,\alpha$, $\left(h_i\right)$ and a nonempty grid of slope indices $\ell\ge0$.
\Ensure A ball at the last iterate after every gradient query.
\State \textbf{if} $D_0=0$ \textbf{then return} $\left\{o\right\}$ at every budget
\State $x_0\gets o$, $\mathcal H\gets\left\{\left(o,D_0\right)\right\}$, $s_{0,\ell}\gets2^{-\ell}/D_0^2$, $A_{0,\ell}\gets s_{0,\ell}D_0^2$
\State Report $C_0$ at budget zero. Use $\omega_\ell=1/\log\left(e+\ell\right)-1/\log\left(e+\ell+1\right)$
\For{$i=1,2,\ldots$}
  \State \textbf{if} $2\mu h_i\notin\left(0,1\right)$ \textbf{then return} the last ball for all later budgets
  \State For each new index, reconstruct its slope and cumulative sum through update $i-1$
  \State Compute $s_{i,\ell}$ from \eqref{eq:ordinary-slope} and query $G_i$ at $x_{i-1}$
  \State \textbf{if} the step path fails its check \textbf{then return} the last ball for all later budgets
  \State $\Gamma_i\gets\kappa h_i^2\|G_i\|^2$, \quad $x_i\gets\Exp_{x_{i-1}}\left(-h_i G_i\right)$, \quad $A_{i,\ell}\gets A_{i-1,\ell}+s_{i,\ell}\Gamma_i$
  \State $t\gets$ upper root of $\sum_\ell\omega_\ell\exp\left(s_{i,\ell}t-A_{i,\ell}\right)=1/\alpha$
  \State $R\gets\min\left\{\sqrt t,\widehat R\left(x_i\right)\right\}$
  \State Apply the gradient projection test and set $R\gets T_i(R)$
  \State $\mathcal H\gets\mathcal H\cup\left\{\left(x_i,R\right)\right\}$, \quad \textbf{report} $\overline B\left(x_i,R\right)$
\EndFor
\end{algorithmic}
\end{algorithm}
With $\mu$ fixed in \eqref{eq:ordinary-slope}, later updates can favor smaller initial slopes. Algorithm~\ref{alg:ordinary-last} lets us add these slopes as needed, each with its full history.

\subsection{Both centers at unknown scale}\label{sec:pr}
When the noise scale is unknown, we use the gradients from a single RSGD trajectory to construct confidence radii for the last iterate and its PR average.
At either center $z$, a bound on $\|\nabla F(z)\|$ gives a radius since $\mu\dist(z,\theta)\le\|\nabla F(z)\|$. If we could sample repeatedly at $z$, the sample mean would estimate $\nabla F(z)$ and deviations from the mean would reflect noise alone. Along an RSGD path, the query point moves. To estimate the noise from the observed gradients, we first correct for the change in the population gradient.

\Needspace{4\baselineskip}
For example, consider the Euclidean quadratic $F(x)=c\|x-\theta\|^2/2$ with known $c>0$. The unknown $\theta$ cancels in $\nabla F(q_j)-\nabla F(z)=c(q_j-z)$, so we can subtract this change to obtain
\[
 Y_j(z)=G_j-c(q_j-z)=\nabla F(z)+\xi_j,\qquad
 Y_j(z)-\bar Y(z)=\xi_j-\bar\xi_N .
\]
Bars denote averages over the $N$ queries. Centering isolates the noise deviations.

On a manifold, averaging errors as in Euclidean space~\cite{bonnerjee2026} requires a common tangent space. We choose to transport each gradient to the fixed point $o$ because the reporting center $z$ may depend on later responses. Since $P_{q_j\to o}$ is fixed before we observe $G_j$, $\widetilde\xi_j=P_{q_j\to o}\xi_j$ retains conditional mean zero. Both centers share $\bar\xi_N=N^{-1}\sum_j\widetilde\xi_j$ in $T_oM$.

To find the analogue of $c(q_j-z)$, follow the path $z\to q_j\to o$. With $v_j=\Log_z q_j$ and $\mathcal T_j=P_{q_j\to o}P_{z\to q_j}$, the gradient identity in Section~\ref{sec:geometry} gives
\[
 P_{q_j\to o}G_j
 =\mathcal T_j\nabla F(z)+\mathcal T_j H_{z,q_j}v_j+\widetilde\xi_j .
\]
The change to subtract now involves the unknown $H_{z,q_j}$. Its eigenvalues lie in $[\mu,L]$, so $c=(L+\mu)/2$ minimizes the worst-case error of the approximation $cI$. This gives
\[
 Y_j(z)=P_{q_j\to o}G_j-c\mathcal T_j v_j,
 \qquad \|H_{z,q_j}-cI\|_{\op}\le\delta=\tfrac12(L-\mu).
\]
Averaging the corrected gradients gives
\begin{equation}
 \underbrace{\bar Y(z)}_{\text{observable}}
 =\underbrace{\overline{\mathcal T}(z)\nabla F(z)}_{\text{transported gradient}}
 +\underbrace{\bar\xi_N}_{\text{common noise}}
 +\underbrace{r_N(z)}_{\text{approximation error}} .
 \label{eq:gradient-decomposition}
\end{equation}
Here $r_N(z)$ averages $\mathcal T_j(H_{z,q_j}-cI)v_j$, so $\|r_N(z)\|\le\delta\,\overline{\|v\|}$. Each transport preserves length, but rotations can shorten the average. The smallest singular value of $\overline{\mathcal T}=\overline{\mathcal T}(z)$ gives the fraction of the length retained in the worst direction. Thus \eqref{eq:gradient-decomposition} gives
\[
 \mu\,\sigma_{\min}(\overline{\mathcal T})\dist(z,\theta)
 \le \|\overline{\mathcal T}\nabla F(z)\|
 \le {\underbrace{\|\bar Y(z)\|}_{\text{observable}}}
 +{\underbrace{\|\bar\xi_N\|}_{\text{unknown}}}
 +{\underbrace{\delta\,\overline{\|v\|}}_{\text{known bound}}} .
\]
A bound on $\|\bar\xi_N\|$ controls the only unknown term for both centers. Since rescaling the errors leaves the moment ratio in Assumption~\ref{as:shape} unchanged, $K$ alone cannot bound this norm. Our test compares the accumulated noise with the sizes of the individual errors. We add quadratic and quartic penalties to the self-normalized exponent of Bercu and Touati~\cite[Lemma~2.1]{bercu2008}.

\Needspace{5\baselineskip}
First consider the noise along a fixed unit vector $V\in T_oM$. For $\lambda>0$, put $y=\lambda\langle V,\widetilde\xi_j\rangle$ and $w=\lambda\|\widetilde\xi_j\|$. By the conditional moment bound in Appendix~\ref{app:tests},
\[
 \E_{j-1}\exp\{y-y^2/2-w^2/10-c_Kw^4\}\le1.
\]
The term $w^2/10$ allows for skewness and $c_Kw^4$ controls large errors. Here $c_K=3.2$ for $1\le K\le3$, $29/4$ for $3<K\le4$ and $3K^3$ otherwise.

Multiplying the factors gives a nonnegative supermartingale $P_N(\lambda V)$ starting at one. Since the errors are unobserved, we use observable bounds $Q_p\ge\sum_j\|\widetilde\xi_j\|^p$ for $p=2,4$. As $y^2\le w^2$,
\[
 \log P_N(\lambda V)\ge
 \underbrace{\lambda N\langle V,\bar\xi_N\rangle}_{\text{scaled noise projection}}
 -\underbrace{\left(\tfrac35\lambda^2 Q_2+c_K\lambda^4 Q_4\right)}_{\text{penalty}} .
\]
For an initial bound, use $\xi_j=G_j-\nabla F(q_j)$ and $\|\nabla F(q_j)\|\le L\dist(q_j,\theta)$ to obtain
\[
 \|\widetilde\xi_j\|\le B_j=\|G_j\|+L\{D_0+\dist(o,q_j)\},
 \qquad Q_2=\sum_j B_j^2,\qquad Q_4=\sum_j B_j^4 .
\]

Projecting along $\bar\xi_N$ gives its norm but requires future responses. We average the exponential over a uniform unit vector $V$~\cite{chugg2025}. By symmetry, $\E_V e^{\lambda N\langle V,\bar\xi_N\rangle}=\E_V\cosh(\lambda N\|\bar\xi_N\|V_1)$, where $V_1$ is the first coordinate of $V$. To allow for different scales, mix over $\lambda_k=2^k$, $k\in\mathbb Z$, with weights $p_k=2/[3(|k|+1)(|k|+2)]$. For a trial norm $t$ this gives the increasing score
\[
 S_N(t)=\sum_k p_k\,\E_V\cosh(\lambda_k Nt V_1)
 \exp\!\left\{-\tfrac35\lambda_k^2 Q_2-c_K\lambda_k^4 Q_4\right\}.
\]
\Needspace{5\baselineskip}
By Ville's inequality, with probability at least $1-\alpha$, $S_N(\|\bar\xi_N\|)\le\sum_k p_k\E_V P_N(\lambda_k V)<1/\alpha$ at every query. Since $S_N$ is increasing, its crossing point bounds $\|\bar\xi_N\|$. The initial bound $r$ then gives a second bound on each error, with $\inf\varnothing=+\infty$.
\[
 \|\bar\xi_N\|\le r=\min\!\left\{\bar B,\ \inf\{t\ge0:S_N(t)\ge1/\alpha\}\right\},
 \quad\text{so}\quad
 \|\widetilde\xi_j\|\le\|\widetilde\xi_j-\bar\xi_N\|+r .
\]
If the errors cluster around their mean, this bound can be much smaller than $B_j\ge LD_0$. To bound the deviations, we add and subtract $\mathcal T_0\nabla F(z)$ in each $Y_j(z)$, where $\mathcal T_0=P_{z\to o}$.
\[
 \begin{gathered}
 Y_j(z)=\mathcal T_0\nabla F(z)+\widetilde\xi_j+e_j,\qquad
 e_j=\underbrace{\mathcal T_j(H_{z,q_j}-cI)v_j}_{\text{Hessian approximation error}}
     +\underbrace{(\mathcal T_j-\mathcal T_0)\nabla F(z)}_{\text{transport error}},\\
 Y_j(z)-\bar Y(z)=(\widetilde\xi_j-\bar\xi_N)+(e_j-\bar e).
 \end{gathered}
\]

\Needspace{5\baselineskip}
As in the quadratic example, the common gradient cancels. The correction error satisfies $\|e_j\|\le b_j=\delta\|v_j\|+\|\mathcal T_j-\mathcal T_0\|_{\op}L\{D_0+\dist(o,z)\}$, so $\|e_j-\bar e\|\le b_j+\bar b$. Hence $\|\widetilde\xi_j-\bar\xi_N\|\le a_j=\|Y_j(z)-\bar Y(z)\|+b_j+\bar b$. If $a_j+r<LD_0$, the bound $\|\widetilde\xi_j\|\le a_j+r$ improves on $B_j$. Thus
\[
 \sum_j\|\widetilde\xi_j\|^2
 =\sum_j\|\widetilde\xi_j-\bar\xi_N\|^2+N\|\bar\xi_N\|^2
 \le\sum_j a_j^2+Nr^2,\qquad
 \sum_j\|\widetilde\xi_j\|^4\le\sum_j(a_j+r)^4 .
\]
At either center we keep the smaller of the old and new bounds for each of $Q_2$ and $Q_4$. A smaller penalty raises $S_N(t)$, so solving again cannot increase $r$. The same mixture dominates every updated score at $\|\bar\xi_N\|$, so each repetition is valid on the original event.

Before sampling we choose the scalar test above, with $t_N(K)=r$, or a directional test that also uses the spread of the corrected gradients along individual directions. The latter excludes an interval of norms if its score is at least $1/\alpha$ throughout. Appendix~\ref{app:tests} specifies the directional score and its adjustment for $7/2<K\le4$.

\begin{samepage}
\begin{proposition}\label{prop:unknown}
Let $e_z$ be an upper bound on $\|r_N(z)\|$ in \eqref{eq:gradient-decomposition}, for instance $e_z=A=\delta\,\overline{\|v\|}$.
Under Assumptions~\ref{as:domain}(a,b) and~\ref{as:shape}, with probability at least $1-\alpha$, every inspection $N\ge1$ satisfies $\|\bar\xi_N\|\le t_N\left(K\right)$ and, for every admissible $z$ with a certified positive lower bound on $\sigma_{\min}\left(\overline{\mathcal T}\right)$,
\begin{equation}
 \dist\left(z,\theta\right)\le R_N^{\rm dir}\left(z\right)
 =\frac{\|\bar Y(z)\|+t_N\left(K\right)+e_z}
        {\mu\,\sigma_{\min}\left(\overline{\mathcal T}\right)}.
 \label{eq:scale-ball}
\end{equation}
\end{proposition}
\end{samepage}

The common bound $t_N(K)$ lets us report the smaller ball at stopping. In Euclidean space $\overline{\mathcal T}=I$. If a positive smallest singular value cannot be certified, the stored balls give $\widehat R(z)$.

At the PR average, displacements can cancel and reduce the approximation error in \eqref{eq:scale-ball}. After $b$ burn-in updates, set $z_{b+1}=x_{b+1}$ and update
\begin{equation}
 z_i=\Exp_{z_{i-1}}\left\{\left(i-b\right)^{-1}\Log_{z_{i-1}}x_i\right\},\qquad i>b+1 .
 \label{eq:pr-center}
\end{equation}
The bound $A$ uses only lengths and misses this cancellation. In Euclidean SGD without burn-in, the PR average uses $x_j$ and the queries use $x_{j-1}$. Thus
\[
 \bar v=\frac1N\sum_{j=1}^N\left(x_{j-1}-z_N\right)
       =\frac1N\sum_{j=1}^N\left(x_{j-1}-x_j\right)=\frac{x_0-x_N}{N}.
\]
In a bounded region $\|\bar v\|=O(1/N)$ even when individual displacements are much larger. For a constant Hessian $H$, this cancellation carries over to $r_N(z_N)=(H-cI)\bar v$.

\Needspace{5\baselineskip}
To retain this cancellation on a manifold, isolate the contribution of $A_z=H(z)-cI$ to $r_N(z)$. Comparing each path through $q_j$ with direct transport $\mathcal T_0$ gives
\[
 \frac1N\sum_{j=1}^N\mathcal T_j A_zv_j
 =\mathcal T_0 A_z\bar v+
   \frac1N\sum_{j=1}^N\left(\mathcal T_j-\mathcal T_0\right)A_zv_j .
\]
The first term retains the cancellation, while the second measures the effect of taking different paths. Their norms sum to at most $\delta(\|\bar v\|+\overline{\beta\|v\|})$, where $\beta_j=\|\mathcal T_j-\mathcal T_0\|_{\op}$.

Hessian variation can offset this cancellation. We use $H(z)$ over the first fraction $h$ of the path from $z$ to $q_j$ and $\|H-cI\|_{\op}\le\delta$ over the rest. The potential reduction in $A$ is linear in $h$, while Assumption~\ref{as:domain}(c) bounds the Taylor error by $\int_0^h L_Ht\|v_j\|^2\,dt=L_Hh^2\|v_j\|^2/2$. At either center we use \eqref{eq:scale-ball} with
\begin{equation}
 e_z=\min_{0\le h\le1}\left\{\left(1-h\right)A
 +h\min\!\left(A,\delta\left[\|\bar v\|+\overline{\beta\|v\|}\right]\right)
 +\tfrac12 h^2 L_H\overline{\|v\|^2}\right\}.
 \label{eq:taylor-allowance}
\end{equation}
Without $L_H$, we take $h=0$ and set $e_z=A$. This choice remains available in \eqref{eq:taylor-allowance}, so $e_z\le A$. When the transports agree and the signed displacements cancel, $h=1$ leaves only $L_H\overline{\|v\|^2}/2$. All choices share the same noise bound, so we can choose $h$ after seeing the data.

\begin{algorithm}[htbp]
\caption{Both centers at unknown scale}\label{alg:scale}
\begin{algorithmic}[1]\small
\Require $o,D_0,\mu,L,K,\alpha$, prescribed steps $\left(h_i\right)$, test, scales and refresh budgets.
\Require Burn-in $b$ for PR and, when available, a bound $L_H$ satisfying Assumption~\ref{as:domain}(c).
\Ensure A ball at each requested center after every gradient query.
\State \textbf{if} $D_0=0$ \textbf{then return} $\left\{o\right\}$ at every budget
\State On any failed domain or path check, retain the last legal report at every later budget and stop
\State $x_0\gets o$, $\mathcal H\gets\left\{\left(o,D_0\right)\right\}$, $\mathcal D\gets\left(\right)$. Report $C_0$ at budget zero
\For{$i=1,2,\ldots$}
  \State Check the query domain, observe $G_i$ at $x_{i-1}$ and append $\left(x_{i-1},P_{x_{i-1}\to o}G_i\right)$ to $\mathcal D$
  \State After checking the step path, take $x_i\gets\Exp_{x_{i-1}}\left(-h_i G_i\right)$
  \State For PR, set $z_i=x_i$ if $i=b+1$. For $i>b+1$ check the averaging path and use \eqref{eq:pr-center}
  \State At a refresh, use $\mathcal D$ to refine $Q_2,Q_4$ and compute a common bound $t_i(K)$ for both centers
  \For{each requested reporting center $z$}
  \State Use $x_i$ for the last iterate or $z_i$ for PR. If unavailable, report $C_0$ and skip to the next center
  \State $R\gets \widehat R\left(z\right)$
  \If{$i$ is a refresh budget}
    \State Compute $e_z$ by \eqref{eq:taylor-allowance}, taking $h=0$ if $L_H$ is unavailable
    \State If $\sigma_{\min}(\overline{\mathcal T})$ has a positive lower bound, set $R\gets\min\{R,R_i^{\rm dir}(z)\}$ using \eqref{eq:scale-ball}
    \State If the same noise event gives a smaller radius at $z$, update $R$ accordingly
    \State $\mathcal H\gets\mathcal H\cup\left\{\left(z,R\right)\right\}$
  \EndIf
  \State \textbf{report} $\overline B\left(z,R\right)$
  \EndFor
\EndFor
\end{algorithmic}
\end{algorithm}
For the rates, add smaller $s_{0,\ell}$ and $\lambda_k$ with fixed weights (Appendix~\ref{app:tests}). Refresh at powers of two or other counts with bounded successive ratios. Round radii up.

\subsection{Sharpening confidence radii with paired gradients}\label{sec:local-curvature}
A conservative $\mu$ understates contraction in \eqref{eq:distance} and inflates the radius in \eqref{eq:scale-ball}. With two queries per update, we adapt symmetric-pair regression (SPR)~\cite[Section~2.3]{chang2026} to sharpen this Hessian bound whether or not $u$ is known.

\begin{figure}[htbp]\centering
\includegraphics{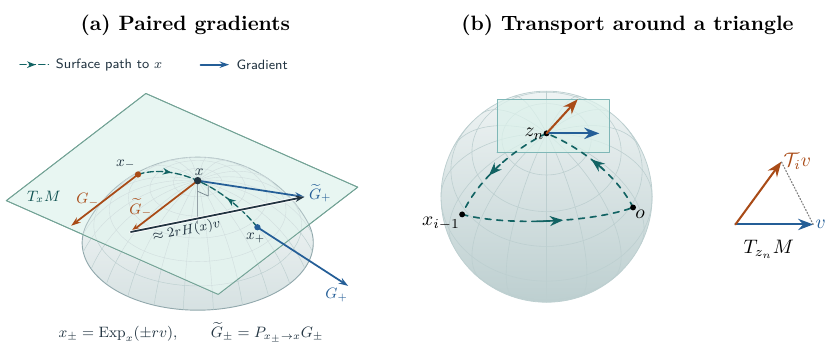}
\caption{Parallel transport on the sphere. (a) Transporting both probe gradients back to $x$ lets us estimate $H\left(x\right)v$ from their difference. (b) The dotted segment in $T_{z_n}M$ joins the original vector to its parallel transport around the triangle.}\label{fig:triangle-transport}
\end{figure}

At $x=x_{i-1}$, choose a unit vector $v_i$ and a probe distance $r_i>0$ before either query. Transport the gradients at $\Exp_x(\pm r_i v_i)$ back to $x$ and denote them by $G_i^\pm$ (Figure~\ref{fig:triangle-transport}(a)). Under Assumption~\ref{as:domain}(a--c), their conditional means satisfy
\[
 \E_{2i-2}G_i^\pm=\nabla F(x)\pm r_i H(x)v_i+e_i^\pm,\qquad
 \|e_i^\pm\|\le L_Hr_i^2/2 .
\]
The half-sum cancels the linear change in the gradient, while the half-difference cancels the common gradient. Thus
\[
 \underbrace{\bar G_i=\tfrac12(G_i^++G_i^-)}_{\text{estimates }\nabla F(x)},
 \qquad
 \underbrace{D_i=\tfrac12(G_i^+-G_i^-)}_{\text{estimates }r_iH(x)v_i}.
\]
The step size $h_i$, fixed before sampling, scales the half-sum in $x_i=\Exp_x(-h_i\bar G_i)$. As $v_i$ cycles through an orthonormal basis, $D_i/r_i$ estimates one column of $H(x)$ at a time. We transport the directions and half-differences to a common point $a$ for a symmetric least squares fit $\widehat H_a$.

How far we can raise $\mu$ depends on the error in $\widehat H_a$. Write $\epsilon_i^\pm$ for the gradient errors transported to $x$. Before sampling, allocate the risks below, reserving $0<\delta_H<\alpha$ for all fits.

When $u$ is known, Assumption~\ref{as:proxy} gives a sub-Gaussian variance proxy of $u/2$ for the noise $(\epsilon_i^+-\epsilon_i^-)/2$ in $D_i$. Choose positive risks $\alpha_I$ for the last iterate and $\alpha_{\rm PR}$ for the PR average with $\delta_H+\alpha_I+\alpha_{\rm PR}\le\alpha$. For the last iterate alone, $\delta_H+\alpha_I\le\alpha$ suffices.

At unknown scale, we treat the two queries separately because Assumption~\ref{as:shape} bounds the moment ratio for each individual gradient error. For each column, consider the errors $\epsilon_i^+$ and $-\epsilon_i^-$ transported to $a$ in query order. The sign change and transport preserve the conditional moment bounds, so the test of Section~\ref{sec:pr} bounds the norm of their average. For the gradient bound shared by both centers, count both queries in each pair and use risk $\alpha-\delta_H$. Without Hessian fits, this test uses all of $\alpha$ under Assumptions~\ref{as:domain}(a,b) and~\ref{as:shape}.

Including probe bias and the movement of $x$ gives $\|\widehat H_a-H(a)\|_{\op}\le e_a$ simultaneously for all fits with probability at least $1-\delta_H$. At any center $z$, Assumption~\ref{as:domain}(c) then gives
\[
 \lambda_{\min}(H(z))\ge
 \underline\lambda(z)=\max\big\{\mu,\lambda_{\min}(\widehat H_a)
 -\underbrace{e_a}_{\text{fit error}}-\underbrace{L_H\dist(a,z)}_{\text{change from }a\text{ to }z}\big\}.
\]
We take the largest available bound, starting at $\mu$.

Let $g_N(z)$ bound $\|\nabla F(z)\|$. At unknown scale we use $g_N(z)=\mu R_N^{\rm dir}(z)$ from \eqref{eq:scale-ball} at either center. With known $u$, the transported half-sums give $g_N(z)$ at the PR average.

\Needspace{5\baselineskip}
At distance $t$ from $z$ toward $\theta$, the smallest eigenvalue is at least $\underline\lambda(z)-L_Ht$. Since the gradient vanishes at $\theta$, integrating the better of this bound and $\mu$ gives
\[
 \phi_z(\dist(z,\theta))\le\|\nabla F(z)\|\le g_N(z),\qquad
 \phi_z(r)=\int_0^r\max\{\mu,\underline\lambda(z)-L_Ht\}\,dt .
\]
The new radius $\phi_z^{-1}(g_N(z))$ is at most $g_N(z)/\mu$ for the same gradient bound. When $L_H=0$, their ratio is $\mu/\underline\lambda(z)$ for $g_N(z)>0$.

For the last iterate with known $u$, we use only earlier pairs since $D_i$ and $\bar G_i$ can be dependent. When the fits and previous ball are valid, averaging along the geodesic gives $H_{x,\theta}\succeq m_i I$ with $m_i=\max\{\mu,\underline\lambda(x)-L_HR_{i-1}/2\}$. The slope recursion becomes
\[
 \frac{1}{2s_i}=
 \underbrace{(1-2m_ih_i+\kappa m_i^2h_i^2)\frac{1}{2s_{i-1}}}_{\text{past uncertainty}}
 +\underbrace{\kappa h_i^2u/2}_{\text{new noise}} .
\]
A larger $m_i$ reduces the first term even when the steps and iterates stay fixed.

SPR can help most when $\mu$ is loose. Estimating the Hessian takes risk $\delta_H$ away from the radius calculation, and pairing halves the number of updates at a fixed query budget. Section~\ref{sec:spr-comparison} examines this tradeoff.

Appendix~\ref{app:pairs} gives the fit errors and the two radii for SPR.

\Needspace{12\baselineskip}
\section{Theoretical analysis}\label{sec:results}
\subsection{Anytime validity}

For ordinary RSGD, Theorem~\ref{thm:last} gives anytime coverage at the last iterate when $u$ is known. When the noise scale is unknown, Theorem~\ref{thm:pr} gives simultaneous coverage at the last iterate and the PR average. Paired gradients also let us report the PR average with known $u$.

Write $C\left(N\right)$ for the ball we report after $N$ queries and $R_N$ for its radius. Fix $0<\alpha<1$ before sampling. For each center we report $C_0$ until it becomes available and retain the last valid ball after a failed check.

\Needspace{6\baselineskip}
\begin{theorem}[Last-iterate coverage]\label{thm:last}
Under Assumptions~\ref{as:domain}(a) and~\ref{as:proxy}, Algorithm~\ref{alg:ordinary-last} gives
\[
 \Pr\left\{\theta\in C_{\rm last}(N)\ \text{for all }N\ge1\right\}\ge1-\alpha .
\]
\end{theorem}

\Needspace{7\baselineskip}
\begin{theorem}[Joint coverage]\label{thm:pr}
Under Assumptions~\ref{as:domain}(a,b) and~\ref{as:shape}, with $K$ fixed before sampling, Algorithm~\ref{alg:scale} gives
\[
 \Pr\left\{\theta\in C_{\rm last}(N)\cap C_{\rm PR}(N)
       \ \text{for all }N\ge1\right\}\ge1-\alpha .
\]
\end{theorem}

\begin{remark}
The joint coverage guarantee in Theorem~\ref{thm:pr} extends to SPR in both noise regimes under the assumptions and risk allocations of Section~\ref{sec:local-curvature}. When $u$ is known, the allocation for the last iterate alone gives the guarantee in Theorem~\ref{thm:last}.
\end{remark}

At any stopping time we may choose among the covered centers using the data so far. The probability of stopping and missing $\theta$ is at most $\alpha$. If we allocate risks $\alpha_1+\alpha_2\le\alpha$ before sampling, we can also choose between the known-$u$ and unknown-scale procedures at stopping.

For example, let $\theta$ be an affine-invariant Fr\'echet mean of positive definite covariance matrices \cite{moakher}. Suppose we stop at a finite time $T$ and report a ball of radius $r_T$ about $X_T$ in the affine-invariant metric. On the simultaneous coverage event,
\[
 e^{-r_T}\le \frac{v^\top\theta v}{v^\top X_Tv}\le e^{r_T}
 \qquad\text{for every }v\ne0.
\]
After stopping, we can therefore choose the direction whose variance we report, for instance a leading eigenvector of $X_T$.

\subsection{Width of confidence sequences}\label{sec:stepsizes}
A failed check freezes the radius. We therefore study its decay on continuing trajectories, defined as those with infinitely many accepted updates. For example, ordinary updates for $F\left(x\right)=\lambda\|x-\theta\|^2/2$ stay in $C_0$ when $\|\xi_i\|\le B$, $\|\theta-o\|+B/\lambda<D_0$ and $0\le\lambda h_i\le1$, since each update is a convex combination of $x_{i-1}$ and $\theta-\xi_i/\lambda$.

Throughout this section, the dimension and PR burn-in are fixed, and the step sizes follow Assumption~\ref{as:steps}.

At unknown scale, ordinary RSGD and SPR refresh at increasing query counts with bounded successive ratios. We assume $\E_{j-1}\|\xi_j\|^2\le V$ almost surely at every query for a fixed $V<\infty$. Together with Assumption~\ref{as:shape}, this bounds the conditional fourth moments by $KV^2$.

\Needspace{8\baselineskip}
\begin{theorem}[Last-iterate width]\label{thm:last-rate}
Consider ordinary RSGD under Theorem~\ref{thm:last} or Theorem~\ref{thm:pr}. Under the width conditions above, almost surely on continuing trajectories,
\[
 R_N=\begin{cases}
 O\left(\sqrt{\log\log N/N}\right),&\text{harmonic steps},\\
 O\left(N^{-\gamma/2}\sqrt{\log N}\right),&\text{polynomial steps}.
 \end{cases}
\]
\end{theorem}

\begin{theorem}[PR width]\label{thm:pr-rate}
Consider ordinary RSGD under Assumptions~\ref{as:domain}(a--c) and~\ref{as:shape} at unknown scale with $L_H$ supplied. Under the width conditions above, almost surely on continuing trajectories, for the PR radius under either schedule,
\[
 R_N=O\!\left(\sqrt{\log\log N/N}\right)
\]
\end{theorem}

\begin{remark}
In SPR, probing away from the iterate can bias the gradient half-sum. Under Assumption~\ref{as:domain}(a--c) with $L_H$ supplied, symmetry cancels the first-order terms and limits the conditional bias to $L_Hr_i^2/2$. At update $i$, use step size $h_i$ and probe distance $r_i=O(i^{-1/4})$ so the bias is $O(i^{-1/2})$. Allocate risks as in Section~\ref{sec:local-curvature}.
With known $u$, use the bound in Assumption~\ref{as:proxy}. At unknown scale, fix $K$ in Assumption~\ref{as:shape} before sampling and transfer the latest PR ball to the last iterate. In both cases, SPR with exact arithmetic and all mixture terms attains the rates in Theorems~\ref{thm:last-rate} and~\ref{thm:pr-rate} almost surely on continuing paths.
\end{remark}

Consider polynomial steps on a scalar quadratic loss with independent gradient errors of common positive variance. After $n$ updates, the last iterate puts most of its weight on roughly the latest $n^\gamma$ errors, giving a standard deviation of order $n^{-\gamma/2}$. When we average the iterates, errors from across the run can cancel, giving fluctuations of order $n^{-1/2}$. The confidence radii also account for repeated inspection through their logarithmic factors.

\Needspace{10\baselineskip}
For ordinary RSGD with known $u$, we can compare the radius with the error itself.

\Needspace{8\baselineskip}
\begin{proposition}[Sharp leading constants]\label{prop:constants}
Under the known-$u$ conditions of Theorem~\ref{thm:last-rate} for ordinary RSGD, take $D_0>0$. Almost surely on continuing paths,
\begin{align*}
 \limsup_{N\to\infty}\frac{N R_N^2}{\log\log N}
 &\le \frac{2u}{\mu^2}
 \quad\text{for harmonic steps},\\
 \limsup_{N\to\infty}\frac{N^\gamma R_N^2}{\log N}
 &\le \frac{\left(1-\gamma\right)u h_0}{\mu}
 \quad\text{for polynomial steps}.
\end{align*}
\end{proposition}

Proposition~\ref{prop:constants} shows that our radius can match the fluctuations of the last iterate down to the leading constant. Consider $F(x)=\mu(x-\theta)^2/2$ on $\mathbb R$. At each query $q_j$ we observe $G_j=\mu(q_j-\theta)+\xi_j$ with independent $\xi_j\sim N(0,u)$. Both inequalities reverse almost surely when the error $|x_N-\theta|$ of unrestricted SGD replaces $R_N$. On continuing paths, Algorithm~\ref{alg:ordinary-last} produces the same iterates. Since simultaneous coverage requires $R_N\ge |x_N-\theta|$ at every update, both bounds are then attained almost surely. With polynomial steps, no tighter ball centered at $x_N$ can remove the factor $\sqrt{\log N}$. The PR average in Theorem~\ref{thm:pr-rate} smooths these fluctuations and gives a faster rate.

Since $q_j-G_j/\mu=\theta-\xi_j/\mu$, even adaptive queries yield independent $N(\theta,u/\mu^2)$ observations. Time-uniform coverage in this Gaussian location model incurs an iterated-logarithm cost~\cite{duchi2024}. Even with arbitrary centers, no confidence sequence can uniformly improve the constant $2u/\mu^2$ for harmonic steps.

\Needspace{5\baselineskip}
\subsection{Curvature effects}\label{sec:geometry-radius}
\begin{figure}[!htb]
\centering
\includegraphics{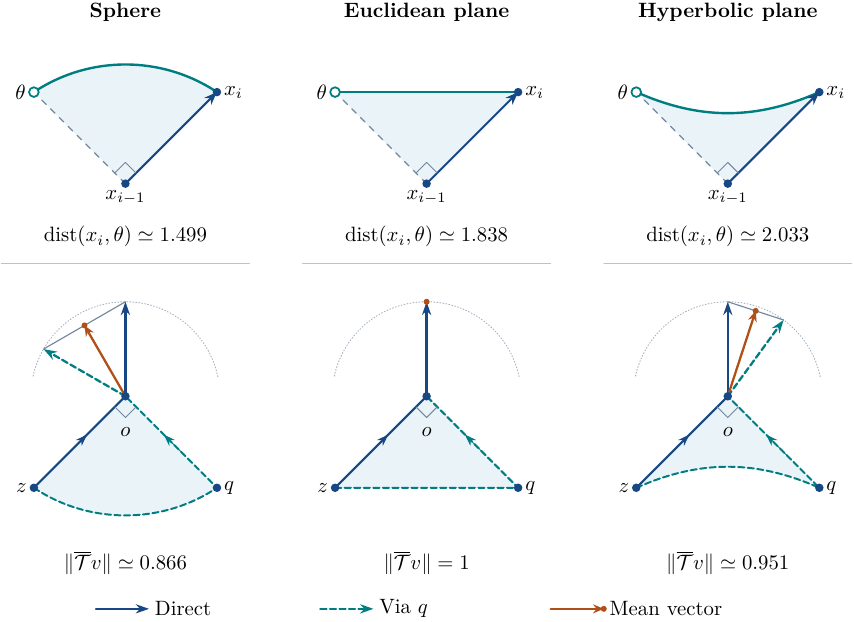}
\caption{Geodesic triangles with legs of length $1.3$, drawn in normal coordinates at the right angle. The rows show distance to $\theta$ after one step (top) and the mean of two transported unit vectors (bottom).}\label{fig:geometry}
\end{figure}

Curvature drops out of the leading constants in Proposition~\ref{prop:constants}, yet it can affect when we stop. Figure~\ref{fig:geometry} uses the same triangle to show how sectional curvature affects distances and how holonomy affects directions.

When $u$ is known, we track the squared distance to $\theta$. The top row fixes the initial distance and the length of a step perpendicular to the direction of $\theta$ (Section~\ref{sec:geometry}). At distance $r$ from $\theta$, the second derivative of half the squared distance along this unit-speed geodesic is $r\cot r$ on the unit sphere, $1$ in the plane and $r\coth r$ on the hyperbolic plane of curvature $-1$. The same step leaves us closest to $\theta$ on the sphere. A step of length $t\le r$ toward $\theta$ gives $(r-t)^2/2$ in all three spaces. Its second derivative is one, so a uniform bound needs $\kappa\ge1$.

Suppose sectional curvature is at least $-a^2$ along minimizing geodesics from accepted update paths to candidates in $C_0$. With $D=R_{\rm dom}+D_0$, Hessian comparison gives $\kappa=aD\coth(aD)$ for $a>0$ and $\kappa=1$ for $a=0$.

\FloatBarrier
 Step $j$ contributes $\Gamma_j=\kappa h_j^2\|G_j\|^2$ to \eqref{eq:distance}. Substituting this expression into the bound following Proposition~\ref{prop:known} gives the squared radius for a single initial slope,
\[
 \frac{A_i+\log(1/\alpha)}{s_i}
 =\frac{s_0D_0^2+\log(1/\alpha)}{s_i}
 +\kappa\sum_{j=1}^i\frac{s_j}{s_i}\,h_j^2\|G_j\|^2 .
\]
Here $\mu$ controls contraction in \eqref{eq:ordinary-slope} and $\kappa$ multiplies the squared steps. Halving $D$ cuts the leading term of $\kappa-1=(aD)^2/3+O((aD)^4)$ by a factor of four. In Proposition~\ref{prop:constants}, the step cost in $A_i$ grows more slowly than the log penalty for the mixture weight, so $\kappa$ drops out of both leading constants.

At unknown scale, curvature can widen the ball even when $\kappa=1$. The copies of $\nabla F(z)$ in \eqref{eq:gradient-decomposition} can partially cancel after transport to $o$ via different $q_j$. The denominator in \eqref{eq:scale-ball} therefore includes $\sigma_{\min}(\overline{\mathcal T})$, the smallest fraction of length retained by the average transport.
In the bottom row of Figure~\ref{fig:geometry}, send a unit vector from $z$ to $o$ directly and via $q$. Carry both copies directly back to $z$, preserving the angle $\phi$ between them. The first returns unchanged. The second has turned through $\phi$ after completing the loop $z\to q\to o\to z$. This parallel transport around a closed loop is called holonomy.

\begingroup
The two unit vectors have equal components along the angle bisector. Their perpendicular components cancel, so their mean has length $\cos(\phi/2)$. On the sphere in Figure~\ref{fig:geometry}, $\phi\simeq60^\circ$ for every direction. The mean retains $86.6\%$ of the gradient length, so dividing by $0.866$ in \eqref{eq:scale-ball} raises the noise term by about $15.5\%$ relative to $t_N(K)/\mu$.

For $N$ paths, fix a unit vector $v$ at $z$ and write $X_j=\mathcal T_jv$ for its copies at $o$. Their mean is $\bar X=\overline{\mathcal T}v$. Since $\|X_j\|=1$, the usual variance decomposition gives
\setdisplayskipstretch{1}
\[
 \underbrace{1-\|\bar X\|^2}_{\text{loss in squared length}}
 =\underbrace{\frac1N\sum\nolimits_{j=1}^N\|X_j-\bar X\|^2}_{\text{variance of the copies}}
 =\frac{1}{2N^2}\sum\nolimits_{j,k=1}^N\|X_j-X_k\|^2.
\]
The more the copies differ in direction, the shorter their mean. Returning along path $j$ takes $X_j$ to $v$ and $X_k$ to $U_{jk}v$ without changing their distance. Thus $\|X_j-X_k\|=\|v-U_{jk}v\|$, where $U_{jk}=\mathcal T_j^{-1}\mathcal T_k$ is the holonomy from $z$ to $o$ along path $k$ and back along path $j$.
\endgroup

Since $\bar X$ minimizes the sum of squares, centering at $\mathcal T_0v=P_{z\to o}v$ gives the upper bound $\overline{\beta^2}$. As $q_j$ moves along its geodesic to $o$, the segment from $z$ to $q_j$ sweeps out a surface of area $S_j$. For orthonormal $X,Y$, the curvature tensor $\operatorname{Rm}(X,Y)$ describes the rotation per unit area to first order. Let $\Lambda$ bound its operator norm over such pairs on these surfaces.
In higher dimensions, the same loop can turn different vectors through different angles. Let $\Phi$ be the largest angle for the loop $z\to q\to o\to z$. To bound $\Phi$, let $\mathcal A(k)$ be the area of a triangle with the same three side lengths on a surface of constant curvature $k$.

For Proposition~\ref{prop:geometry}(b), assume $zqo$ is nondegenerate and the stated curvature bounds hold throughout the strongly convex normal domain of Assumption~\ref{as:domain}(a). Take $0<k_0\le k_1$ and $C=(7k_1-k_0)/6$. For positive curvature require all sides to be shorter than $\pi/(2\sqrt{k_1})$.

\begingroup\setdisplayskipstretch{1}
\begin{proposition}[Curvature and holonomy]\label{prop:geometry}
\leavevmode
\begin{enumerate}[label=(\alph*),leftmargin=*,nosep]
\item For every admissible $z$ in Proposition~\ref{prop:unknown}, $\beta_j=\|\mathcal T_j-\mathcal T_0\|_{\op}\le\Lambda S_j$ and
\[
 1-\sigma_{\min}^2(\overline{\mathcal T})
 =\max_{\|v\|=1}\frac{1}{2N^2}\sum\nolimits_{j,k=1}^N\|v-U_{jk}v\|^2
 \le\Lambda^2\overline{S^2}.
\]
\item For the two equally weighted paths, $\sigma_{\min}(\overline{\mathcal T})=\cos(\Phi/2)$. In every dimension $d\ge2$,
\[
 \left\{
 \begin{alignedat}{2}
  k_0\mathcal A(k_0)\le{} &\Phi\le\min\{\pi,C\mathcal A(k_1)\}
    &\qquad&\text{if } k_0\le\operatorname{sec}\le k_1,\\
  &\Phi=0 &&\text{if } \operatorname{sec}=0,\\
  k_0\mathcal A(-k_0)\le{} &\Phi\le\min\{\pi,C\mathcal A(-k_0)\}
    &&\text{if } -k_1\le\operatorname{sec}\le-k_0.
 \end{alignedat}
 \right.
\]
\end{enumerate}
\end{proposition}\endgroup

By part~(a), $\sigma_{\min}(\overline{\mathcal T})=1$ exactly when every $U_{jk}$ is the identity.

\Needspace{3\baselineskip}
For $v_j=\Log_z q_j$, smoothness gives $\beta_j=O(\|v_j\|)$. Thus $1-\sigma_{\min}^2(\overline{\mathcal T})$ and the term $\overline{\beta\|v\|}$ in \eqref{eq:taylor-allowance} are $O(\overline{\|v\|^2})$. Under Theorem~\ref{thm:pr-rate} this mean squared distance tends to zero almost surely at PR refreshes on continuing paths. The algorithm needs neither $\Lambda$ nor $S_j$.

\begin{samepage}
For two equally weighted paths with $\Phi<\pi$, the noise term in \eqref{eq:scale-ball} is $t_N(K)/[\mu\cos(\Phi/2)]$. In part~(b), $\Phi=0$ in the flat case and either sign of curvature forces cancellation in some direction. For constant curvature $k$, $\Phi=|k|\mathcal A(k)$. In either curved case, shrink the sides in fixed proportions with $k_0,k_1$ fixed. Then $\Phi=\Theta(\mathcal A(0))$. Since $1/\cos(\Phi/2)-1$ is quadratic near zero, the relative increase in the noise term is $
  \sigma^{-1}_{\min}(\overline{\mathcal T})-1
  =\Theta\bigl(\mathcal A(0)^2\bigr).$
\end{samepage}

\FloatBarrier

\section{Simulation studies}\label{sec:numerics}
We first compare confidence radii at the same SGD estimates. On curved spaces we follow both centers and examine when learning a Hessian bound justifies two queries per update.

A single gradient response counts as one query and a pair as two. Each method uses the common base schedule at its own update index. At 2,000 queries we compare arithmetic mean radii, carrying forward the last report after a stop. A ratio below one favors the numerator. Our second measure is the root mean squared distance to the minimizer (RMSE). Each regression setting in Sections~\ref{sec:euclidean-regression} and~\ref{sec:unknown-exp} uses 500 matched paths. The nominal coverage level is $95\%$ throughout.

Appendix~\ref{app:settings} gives the simulation settings and the moment checks for the walking study.

\subsection[Regression with known u]{Regression with known $u$}\label{sec:euclidean-regression}
In ridge least squares we sample one of two equally weighted data blocks and add noise. In binary logistic regression we draw fresh Bernoulli labels in two strata. Each method receives the same directional noise bound and takes steps $h_i=1/\left[2\left(i+2\right)\right]$ or $\left(0.4/L\right)i^{-2/3}$. Both benchmarks use an earlier radius to bound the next noise term. Our recursion \eqref{eq:ordinary-slope} keeps the unknown distance in that calculation.

\begin{table}[htbp]\centering\small
\caption{Ratios of mean radii at the last iterate with known $u$ and 2,000 gradient queries. In each entry $a/b$, $a$ compares ordinary SGD with Aolaritei et al.\ and $b$ compares it with Bonnerjee and Ramdas (BR).}\label{tab:regression-last}
\begin{tabular}{@{}llccccc@{}}\toprule
&&\multicolumn{5}{c}{Variance per gradient coordinate}\\
\cmidrule(l){3-7}Model & Schedule & $0.1$ & $0.2$ & $0.3$ & $0.5$ & $1$\\\midrule
Least squares & Harmonic & 0.45/0.67 & 0.45/0.65 & 0.45/0.64 & 0.45/0.63 & 0.46/0.62\\
 & Polynomial & 0.46/0.60 & 0.46/0.59 & 0.46/0.58 & 0.46/0.57 & 0.46/0.56\\
Binary logistic & Harmonic & 0.42/0.62 & 0.42/0.60 & 0.42/0.59 & 0.42/0.58 & 0.42/0.57\\
 & Polynomial & 0.47/0.77 & 0.45/0.72 & 0.44/0.70 & 0.43/0.67 & 0.42/0.64\\
\bottomrule\end{tabular}
\end{table}
The benchmark projections never activated, so all three methods reported at identical centers. Our mean radius was smaller than both benchmark means in every setting in Table~\ref{tab:regression-last}. The ordering held at 100, 500 and 1,000 queries as well. All pointwise paired bootstrap intervals at the $95\%$ level lay below one. Our balls covered the minimizer at every budget on 9,999 of 10,000 paths.

The slope mixture alone accounted for most of the precision. For the reported radii we also used the prior, stored balls and gradient projections. Together they reduced the terminal radius on every path, with a median ratio of mean radii of $0.986$ across settings. At the same budget ordinary SGD also gave smaller mean radii than paired SPR in all 20 settings.

\subsection{Unknown noise scale}\label{sec:unknown-exp}
With unknown scale we apply Algorithm~\ref{alg:scale} to both centers of ordinary SGD. The same gradients determine both radii. At the last iterate the benchmark is BR's bounded-gradient betting bound \cite[Proposition~1]{bonnerjee2026}. At the PR average we compare with their normal mixture \cite[Corollary~2.4(i) and Theorem~3.1]{bonnerjee2026} and with the asymptotic Gaussian mixture (GM) of Xie et al.\ \cite{xie2024}, which also uses sample Hessians. BR receives a bound $G$ on gradient norms, common to all four noise levels within a model. For the normal mixture the range $\left[-G,G\right]$ of each unit projection gives a conditional sub-Gaussian proxy $G^2$ by Hoeffding's lemma \cite{hoeffding1963}.

We studied ten two-parameter models with $K=3$, $c_K=3.2$ and coordinate noise standard deviations $\sigma=0.2,0.3,0.5,1$. Nine models add bounded, position-dependent noise to a population gradient. Binary logistic regression uses 2 to 50 fresh labels per gradient. The step size was $h_i=1/\left[2\left(i+2\right)\right]$ or $\left(0.4/6\right)i^{-2/3}$, and averaging began with the first update. All ordinary paths completed 2,000 updates, and both balls covered at every inspection on each path. Table~\ref{tab:scale-study} shows three models.

\begin{table}[!htb]\centering\small
\caption{Ratios of mean radii for ordinary RSGD at 2,000 gradient queries with $K=3$. The upper panel divides our mean radius by a numerical lower bound for the BR betting mean. In the lower panel $a/b$ gives the ratios of our PR mean radius to the BR normal mixture and to the mean length of the GM major semiaxis, respectively.}\label{tab:scale-study}
\setlength{\tabcolsep}{5pt}
\begin{tabular}{@{}llcccc@{}}\toprule
&&\multicolumn{4}{c}{$\sigma$}\\
\cmidrule(l){3-6}Model & Schedule & $0.2$ & $0.3$ & $0.5$ & $1$\\
\midrule\multicolumn{6}{@{}l}{Last iterate (BR betting)}\\
Least squares & Harmonic & 0.15 & 0.22 & 0.34 & 0.55\\
 & Polynomial & 0.09 & 0.13 & 0.20 & 0.38\\
\addlinespace[2pt]
Binary logistic & Harmonic & 0.59 & 0.66 & 0.69 & 0.69\\
 & Polynomial & 0.22 & 0.31 & 0.47 & 0.70\\
\addlinespace[2pt]
Poisson & Harmonic & 0.16 & 0.22 & 0.35 & 0.58\\
 & Polynomial & 0.09 & 0.12 & 0.20 & 0.39\\
\midrule\multicolumn{6}{@{}l}{PR average (BR normal mixture / GM)}\\
Least squares & Harmonic & 0.012/2.34 & 0.018/2.35 & 0.029/2.35 & 0.062/2.46\\
 & Polynomial & 0.018/3.49 & 0.023/3.05 & 0.033/2.65 & 0.063/2.49\\
\addlinespace[2pt]
Binary logistic & Harmonic & 0.049/3.87 & 0.074/3.92 & 0.122/3.93 & 0.246/4.04\\
 & Polynomial & 0.056/4.45 & 0.079/4.23 & 0.124/4.00 & 0.241/3.96\\
\addlinespace[2pt]
Poisson & Harmonic & 0.013/1.90 & 0.020/1.93 & 0.033/1.95 & 0.070/2.08\\
 & Polynomial & 0.017/2.45 & 0.023/2.21 & 0.034/2.03 & 0.068/2.01\\
\bottomrule\end{tabular}
\end{table}
At the last iterate, ordinary SGD and BR betting gave identical centers at all four inspections. Our mean radius was smaller in all 80 settings at 2,000 queries. Using the numerical lower bounds on the BR means as denominators, the median ratio was $0.337$ under harmonic steps and $0.197$ under polynomial steps.

At the PR average, the BR normal mixture remained at the prior cap in all nine continuous models because of the support bound $G^2$. The fixed mixture has expected squared radius $O\left(\log N/N\right)$ under polynomial steps, compared with $O\left(\log\log N/N\right)$ for the stitching and betting alternatives of BR \cite[Theorem~3.2]{bonnerjee2026}.

GM and ordinary SGD reported at the same PR center on every matched path at equal gradient budgets. For binary logistic regression with polynomial steps, the ratio of our mean radius to the mean length of the GM major semiaxis had a median of $4.12$ across the four noise levels. GM gave narrower regions in every setting, including when we counted its additional Hessian evaluations. Its guarantee is asymptotic. Under polynomial steps and equal gradient budgets, the number of paths covering at every update from 1,000 through 2,000 ranged from 1 to 489 out of 500 for the GM ellipsoid and from 1 to 490 for its enclosing ball. The GM theorem does not cover harmonic steps.

At a fixed budget, a paired procedure can take only half as many updates. Ordinary SGD gave smaller mean radii than paired SPR at both centers in all 80 settings.

\subsection{Sphere and hyperbolic plane}\label{sec:curved-study}
The top row of Figure~\ref{fig:geometry} holds the step length and angle fixed. In an RSGD run both vary with the observed gradient. At distance $r=\dist\left(x,\theta\right)$ the radial loss is $c_2t+c_4t^2/2$, with $t=1-\cos r$ on the sphere and $t=\cosh r-1$ on the hyperbolic plane. On each manifold we compare $\left(c_2,c_4\right)=\left(10,0\right)$ and $\left(2,20\right)$.

\begin{figure}[!htb]\centering
\includegraphics{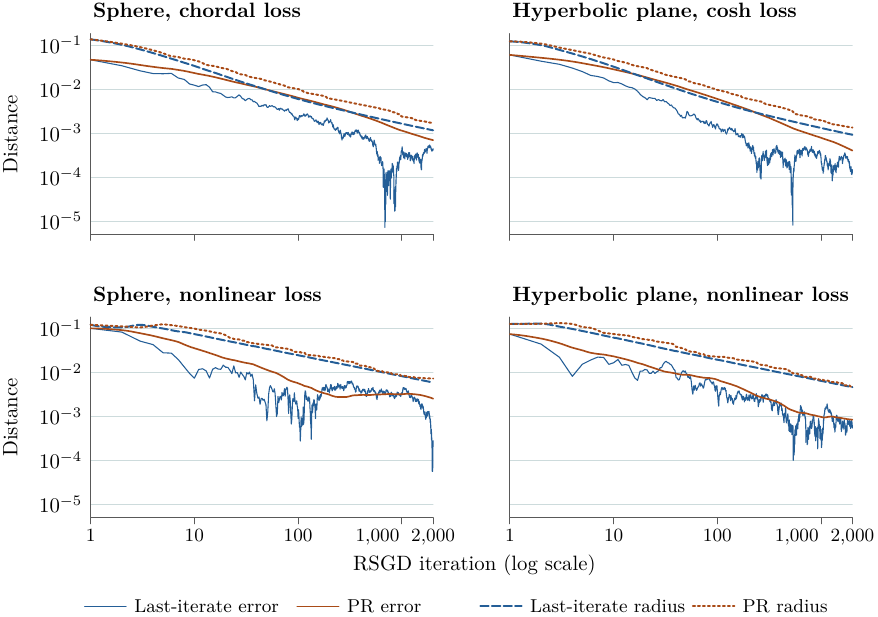}
\caption{Distance to the minimizer and confidence radius on the first ordinary RSGD path for each loss. Blue denotes the last iterate and orange the PR average. Solid lines show errors, dashed and dotted lines the corresponding radii. Both axes use the same logarithmic scales across panels.}\label{fig:curved-radii}
\end{figure}

The PR average started at $x_1$. With known $u$, we transferred the stored balls to $z_i$ using $\widehat R\left(z_i\right)$ from Section~\ref{sec:ordinary-last}. This use of the triangle inequality gives both centers the same coverage event. The transport triangles enter the unknown-scale experiment below. In Figure~\ref{fig:curved-radii} both errors stayed inside their radii throughout all four runs. Across 300 paths per setting, the number with coverage at every inspection ranged from 294 to 300. On both manifolds the nonlinear loss gave a mean radius at the last iterate about five times that for the linear function of $t$ at update 2,000.

For both choices of $(c_2,c_4)$ we found a smaller mean radius at the last iterate on the hyperbolic plane, even though its multiplier $\kappa$ was larger. For the losses linear in $t$, the mean radius after 2,000 queries was $0.000901$ on the hyperbolic plane and $0.001148$ on the sphere. The step contribution in Section~\ref{sec:geometry-radius} helps explain this ordering. With the same distance bound $D=0.7$, we used $\mu=c_2\cos D$ with $\kappa =1$ for sphere and $\mu=c_2$ with $\kappa=D\coth D$ for Hyperbolic plane.

\par On the hyperbolic plane the larger value of $\mu$ gave smaller step sizes $h_i=1/[\mu(i+2)]$ and changed the slopes in \eqref{eq:ordinary-slope}. The step size and $\kappa$ enter together in $\Gamma_i=\kappa h_i^2\|G_i\|^2$. At the same update the ratio of the hyperbolic to the spherical coefficient on $\|G_i\|^2$ is $=D\coth(D)\cos^2(D)\simeq 0.678.$
Here the smaller step size more than offsets the larger geometric multiplier in this coefficient. The observed gradient norms and the slope weights also enter the reported radii.

At unknown scale we computed both radii on each of eight ordinary spherical paths per setting. At coordinate noise standard deviation one and 2,000 calls, the mean polynomial-step radius was $0.0841$ radians at the last iterate and $0.0734$ at its PR average.

\FloatBarrier
\subsection{Hessian bounds from paired gradients}\label{sec:spr-comparison}
\begin{figure}[!htb]\centering
\includegraphics{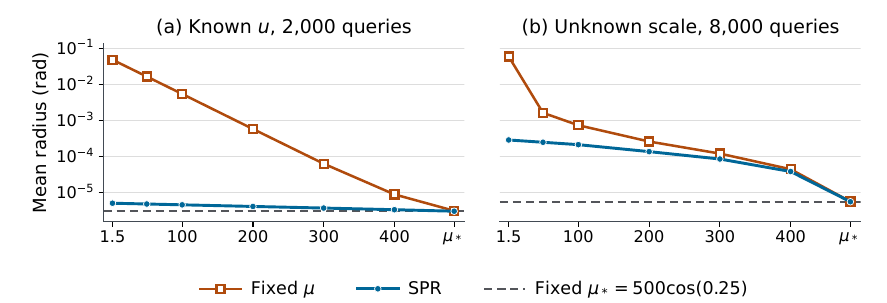}
\caption{Mean last iterate radius against the initial lower bound $\mu$. Both curves use the same gradient pairs and risk $0.045$ for the radius. The dashed line uses $\mu_*$ throughout.}\label{fig:spr-sphere}
\end{figure}

To see how much precision SPR can recover, consider the spherical loss $500(1-\cos r)$ with Hessian $500\cos(r)I$. On $r\le0.25$ we can use $\mu_*=500\cos(0.25)\simeq484.46$. Within each panel of Figure~\ref{fig:spr-sphere} we varied $\mu$ on 300 fixed paired paths with steps $h_i=(0.4/500)i^{-2/3}$.

With known $u$, using $m_i$ in place of $\mu=1.5$ reduced the mean radius from $0.04842$ to $5.177\times10^{-6}$ radians, a factor of about 9,350. The SPR mean was only $1.62$ times the $3.188\times10^{-6}$ obtained with $\mu_*$ alone. At unknown scale, the radius still depends on $\mu$, which enters the gradient correction before we apply $\phi_z^{-1}$.

\begin{table}[!htb]\centering\small
\caption{Ratio of mean radii (SPR to ordinary RSGD) at equal query budgets and total risk $0.05$. Ratios below one favor SPR. Each mean uses 300 paths.}\label{tab:hessian-radius}
\setlength{\tabcolsep}{11pt}
\begin{tabular}{@{}cccccccc@{}}\toprule
 & Known $u$ & \multicolumn{6}{c}{Unknown scale}\\
\cmidrule(lr){2-2}\cmidrule(l){3-8}
 & 2,000 & \multicolumn{2}{c}{2,000} & \multicolumn{2}{c}{4,000} & \multicolumn{2}{c}{8,000}\\
\cmidrule(lr){3-4}\cmidrule(lr){5-6}\cmidrule(l){7-8}
$\mu$ & Last & Last & PR & Last & PR & Last & PR\\\midrule
1.5 & $5.75\times 10^{-5}$ & 1.000 & 0.999 & 0.0113 & 0.0113 & 0.00752 & 0.00752\\
50 & $1.74\times 10^{-4}$ & 1.488 & 1.502 & 0.348 & 0.351 & 0.249 & 0.251\\
100 & $6.94\times 10^{-4}$ & 1.662 & 1.685 & 0.657 & 0.665 & 0.497 & 0.503\\
200 & 0.0115 & 1.548 & 1.621 & 0.994 & 1.039 & 0.840 & 0.874\\
300 & 0.197 & 1.637 & 1.738 & 1.330 & 1.407 & 1.218 & 1.281\\
400 & 1.043 & 1.643 & 1.820 & 1.535 & 1.686 & 1.495 & 1.626\\
$\mu_*$ & 1.001 & 1.508 & 1.938 & 1.593 & 1.958 & 1.606 & 1.948\\
\bottomrule\end{tabular}
\end{table}

Ordinary RSGD uses all of $0.05$ for the radius. SPR reserves $0.005$ for the fit and takes half as many steps for the same query budget. With known $u$ at $\mu=300$, SPR cut the mean radius by $80\%$ relative to ordinary RSGD (Table~\ref{tab:hessian-radius}). At $\mu=400$, SPR gave a $62\%$ smaller radius than paired RSGD with fixed $\mu$ but a $4.3\%$ larger radius than ordinary RSGD.

At unknown scale, the tighter Hessian bounds rarely offset the cost of pairing at 2,000 queries, but by 8,000 queries SPR gave smaller mean radii at both centers for the four smallest values of $\mu$.

\FloatBarrier

\section{Real data analysis}\label{sec:data}
We used the UCI smartphone study \cite{uci,anguita} to estimate how much acceleration variability differs across directions during walking. Our target is the ratio of the largest to the smallest eigenvalue of a mean covariance matrix that gives each of 30 volunteers equal weight. Pooling the training and test partitions gave 1,722 walking windows. A waist-mounted phone recorded three channels of body acceleration at 50 Hz. Each window contains 128 readings per channel, with $50\%$ overlap between successive windows. Each $3\times3$ sample covariance $A$ was positive definite, with entries in squared units of gravitational acceleration.

At each update we sample a volunteer uniformly, then sample one of that volunteer's walking windows uniformly. We repeat both draws independently with replacement. This makes the gradient unbiased for the empirical objective even though successive windows overlap. Our confidence balls measure the error from sampling this fixed archive.

We use the affine-invariant metric on positive definite matrices \cite{moakher}. Under an invertible linear transformation of the three channels, the mean transforms in the same way as each covariance matrix. We report the principal variances in the original sensor coordinates. For a sampled covariance $A$, write
\[
 d\left(X,A\right)=\left\|\log\left(X^{-1/2}AX^{-1/2}\right)\right\|_F,\qquad
 \theta=\arg\min_{X\succ0}\tfrac12\E d\left(X,A\right)^2 .
\]
The stochastic gradient is $-\Log_X A$. Starting at $o=e^{-4}I$, we move a fraction $1/\left(i+2\right)$ of the way from $x_{i-1}$ to $A_i$ along the connecting geodesic. The intrinsic PR average includes every update, starting with the first.

\begin{figure}[htbp]
\centering\includegraphics{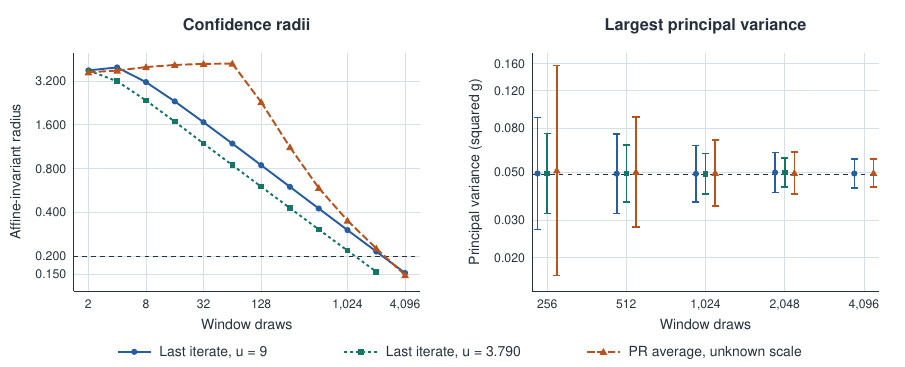}
\caption{Walking accelerations. Left, affine-invariant radii at successive inspections of the same RSGD path. Right, intervals for the largest principal variance from 256 draws onward. The horizontal lines mark the stopping tolerance (left) and the largest principal variance of the full archive mean (right). Each trace ends at its first crossing of the tolerance. Both axes in each panel use logarithmic scales.}\label{fig:walking-sequences}
\end{figure}

All 1,722 matrices lie within distance three of $o$. We used $D_0=3$, $\mu=1$ and $\kappa=L=4.250$. The support ball gives $u=9$ for the last iterate. At unknown scale we took $h=0$ in \eqref{eq:taylor-allowance} and checked the conditional moment bound with $K=3$ before each draw. These checks required eight passes through the archive, in addition to the random draws counted in Figure~\ref{fig:walking-sequences}.

We inspected the radii at powers of two starting at two draws. With $u=9$, the last iterate first reached our tolerance of $0.200$ at 4,096 draws, with radius $0.154$. At unknown scale we stopped when either ball reached the tolerance and selected the smaller one. At 2,048 draws the two radii were $0.247$ and $0.226$. At 4,096 draws they fell to $0.159$ at the last iterate and $0.149$ at the PR average. The PR ball was narrower even though the last iterate was closer to the full archive mean. The errors were $0.019$ at the last iterate and $0.022$ at the average.

At the stopping time, the PR estimate had largest and smallest principal variances of $0.050$ and $0.014$ in squared units of gravitational acceleration. Its ball gave the interval $\left[0.042,0.058\right]$ for the largest principal variance. For a center $Z$ and radius $R$, the ratio of extreme principal variances at $\theta$ is at least $\exp\left(-\sqrt{2}R\right)\lambda_{\max}\left(Z\right)/\lambda_{\min}\left(Z\right)
 $
on the coverage event. Using the unrounded eigenvalues, we estimated the ratio at the PR average as $3.676$, with a lower confidence bound of $2.980$. Solving the estimating equation over all windows gave $3.598$. The corresponding lower bound with $u=9$ was $2.957$. Each procedure used its own $95\%$ confidence level.

Using the archive diameter to bound the noise halved the number of draws. The squared affine-invariant diameter of the archive was $15.151$. By the contraction of $\Log_X$ and Hoeffding's lemma \cite{hoeffding1963}, a quarter of this squared diameter gives a valid directional proxy. With $u=3.790$ rounded upward, the last iterate radius fell from $0.219$ at 1,024 draws to $0.157$ at 2,048. The resulting lower bound on the variance ratio was $2.955$.

\section{Discussion}\label{sec:discussion}
The gradients that drive RSGD also give confidence balls for the minimizer with simultaneous coverage over time. We can therefore stop as soon as the radius falls below a prescribed tolerance. With a known noise bound, the leading constants for the last-iterate radius are sharp under both harmonic and polynomial steps. At unknown scale, joint coverage lets us choose the smaller ball at stopping, whether it is centered at the last iterate or at the PR average. The PR radius retains the iterated-logarithm rate even with polynomial steps. Sectional curvature controls how much a step can increase squared distance, while holonomy can widen the ball through partial cancellation of the transported gradients.

Our rate results treat the dimension $d$ as fixed. In the ridge regression comparisons at $d=3,4,8,16$, the relative gains over the finite-sample benchmarks declined as $d$ increased. Future work could quantify the dependence of the radii on $d$. One question at unknown scale is whether the directional spread of the corrected gradients can help reduce the penalty based on fourth powers of the noise norms. The spherical experiments suggest a second direction. A tighter Hessian bound from SPR did not always offset the cost of two queries per update. The rule based on past observations could use ordinary updates while an earlier fit certifies a lower bound above $\mu$ and resume pairing when that advantage disappears.

\clearpage
\normalsize
\appendix
\setstretch{1}
\section{Computing the confidence radii}\label{app:tests}

\paragraph{Grids for the width results.}
Keep the original weights and reconstruct each new component from the full history. Eventually Algorithm~\ref{alg:ordinary-last} includes $0\le\ell\le 2\lceil\log_2(i+2)\rceil$ for harmonic steps and $0\le\ell\le i$ for polynomial steps. At all sufficiently late refreshes Algorithm~\ref{alg:scale} includes $-\max\{12,\lceil\log_2 N\rceil+4\}\le k\le12$. Round scores down and radii up.

\paragraph{The projection test in Algorithm~\ref{alg:ordinary-last}.}
For a candidate $\vartheta\in C_0$ put $Z_j(\vartheta)=\dist(x_j,\vartheta)^2$,
$a_\ell=\exp\{s_{0,\ell}(Z_0(\vartheta)-D_0^2)\}$ and $\nu=\mu/u$.
The projection score at update $i$ is
\[
 Q_i(\vartheta)=\exp\!\left\{\nu\sum_{j=1}^i
 \left(\langle\Log_{x_{j-1}}\vartheta,G_j\rangle+\tfrac{\mu}{2}Z_{j-1}(\vartheta)\right)\right\}.
\]
Splitting the remaining weight $1-a_\ell$ equally between the tests gives the exclusion score
\[
 \sum_\ell\omega_\ell\left[
 \frac{1+a_\ell}{2a_\ell}\exp\{s_{i,\ell}Z_i(\vartheta)-A_{i,\ell}\}
 +\frac{1-a_\ell}{2}Q_i(\vartheta)\right].
\]
Bisect $[0,R]$. Accept $r<R$ only if a lower bound on this score reaches $1/\alpha$ throughout $r<\dist(x_i,\vartheta)\le R$ inside all stored balls. Set $T_i(R)$ to the smallest accepted trial value, or to $R$ if none passes. Each summand of $\log Q_i/\nu$ is at least the minimum of $\mu t^2/2-t\|G_j\|$ over the feasible interval for $t=\dist(x_{j-1},\vartheta)$.

\paragraph{Conditional moment bound.}
Under Assumption~\ref{as:shape}, let $a\in T_oM$ be any vector fixed before response $j$. With $y=\langle a,\widetilde\xi_j\rangle$, $w=\|a\|\|\widetilde\xi_j\|$ and $c_K$ as in Section~\ref{sec:pr},
$\E_{j-1}\exp\{y-y^2/2-w^2/10-c_Kw^4\}\le1$.
For the angular average in $S_N$, use
$\E_V\cosh(tV_1)=\sum_{m\ge0}(t^2/4)^m/[m!(d/2)_m]$,
where $(x)_m=\prod_{j=0}^{m-1}(x+j)$. Partial sums give lower bounds. The rates use the full angular average.

\paragraph{Directional refinement in Algorithm~\ref{alg:scale}.}
An upper bound $Q_{\rm op}$ on $\lambda_{\max}(\sum_j\widetilde\xi_j\widetilde\xi_j^\top)$ limits the penalty along any direction. Start at $Q_{\rm op}=Q_2$. Put $C=N^{-1}\sum_j(Y_j-\bar Y)(Y_j-\bar Y)^\top$ and $s=\sqrt{\overline{b^2}}$ using Section~\ref{sec:pr}. For $\|\bar\xi_N\|\le r$, retain the smaller of each previous bound and
\[
 Q_2=N\{(\sqrt{\operatorname{tr} C}+s)^2+r^2\},\qquad
 Q_{\rm op}=N\{(\sqrt{\lambda_{\max}(C)}+s)^2+r^2\},\qquad
 Q_4=\sum_j(a_j+r)^4 .
\]
Let $S_N^{q,c}$ denote $S_N$ with penalty $\lambda_k^2(Q_{\rm op}/2+qQ_2)+c\lambda_k^4Q_4$. Start with $S_N^{1/10,c_K}$. For $7/2<K\le4$ take its pointwise minimum with $S_N^{3/40,31/4}$. Reduce $r$ to $l$ only if the score reaches $1/\alpha$ throughout $(l,r]$.

When $\overline{\mathcal T}$ is invertible, a bound on one projection can further reduce the radius. Put $g=\overline{\mathcal T}^{-1}\bar Y$ and $b=\overline{\mathcal T}^{-\top}g$. If the same test bounds $|\langle b,\bar\xi_N\rangle|\le u_b$ and $\sigma_{\min}(\overline{\mathcal T})\ge s_0>0$, compare \eqref{eq:scale-ball} with
\[
 \frac{1}{\mu}\left\{\sqrt{\|g\|^2+t_N(K)^2/s_0^2+2u_b}+e_z/s_0\right\}.
\]
The choice $u_b=\|b\|t_N(K)$ always applies. In a flat chart, $\|\nabla F(z)-g_0\|\le e$ also gives a ball for $\theta$ centered at $z-(1/\mu+1/L)g_0/2$ with radius $(1/\mu-1/L)\|g_0\|/2+e/\mu$.

\clearpage
\section{Computing the SPR radii}\label{app:pairs}
Epoch $k\ge0$ starts at $a$ and runs for $2^k$ cycles. Transport an orthonormal frame fixed at $a$ to $x=x_{i-1}$ before probing. Update the fit after each cycle and retain earlier fits. Write $\delta_k=\delta_H/[(k+1)(k+2)]$, $W_i=P_{x\to a}D_i$ and $B_i=L_Hr_i^2/2$. Keep the last report between queries of a pair and after any failed check.

\paragraph{Fits at unknown scale.}
Use each frame axis once per cycle at a common epoch radius $r$. For the $m$ pairs $I_j$ along axis $e_j$, let $A e_j=\sum_{i\in I_j}W_i/(mr)$. Apply the scalar test of Section~\ref{sec:pr} at risk $\delta_k/d$ to the $2m$ signed errors in Section~\ref{sec:local-curvature}, with moment sums over these queries only. Denote the bound on the norm of their mean by $t_j$. Use
\[
 \widehat H_a=(A+A^\top)/2,\qquad
 e_a^2=\sum_{j=1}^d\left(\frac{t_j}{r}+\frac{L_Hr}{2}
 +\frac{L_H}{m}\sum_{i\in I_j}\dist(a,x_{i-1})\right)^2 .
\]
Algorithm~\ref{alg:scale} uses both original endpoints, without sign changes, for the gradient bound. Compare $\phi_z^{-1}(g_N(z))$ with the stored radius $\widehat R(z)$ at each center.

\paragraph{Fits and radii with known $u$.}
Use both signs of every axis at the same radius per cycle. For $X_i=\pm r_i e_j$ and $w=u/2$, sum over completed cycles of this epoch to obtain $\sum_i X_iX_i^\top=qI$, $A=\sum_iW_iX_i^\top$ and $c_j=\sum_{i:X_i=\pm r_i e_j}r_i[B_i+L_Hr_i\dist(a,x_{i-1})]$. For $\rho>0$ fixed at epoch start and $(c_d',b_d)=(2,d\log9)$, or $(1,0)$ if $d=1$, use
\[
 \widehat H_a=\frac{A+A^\top}{2q},\qquad
 e_a=\frac{\|c\|+c_d'\sqrt{2(\rho+wq)\{\log(1/\delta_k)+b_d+\tfrac12\log(1+wq/\rho)\}}}{q}.
\]
Before the next pair, intersect $[\mu,L]$ with the spectral ranges of earlier fits enlarged at each end by $e_a+L_H\{\dist(a,x)+R_{i-1}/2\}$. Use $[m_i,M_i]$ for the result, defaulting to $[\mu,L]$ if unresolved or empty. Check $0<\kappa m_i h_i<1$ and $\kappa(m_i+M_i)h_i\le2$.
Starting with $p_0=1$, $V_0=0$, compute
\[
 \begin{aligned}
 p_i&=p_{i-1}(1-2m_i h_i+\kappa m_i^2 h_i^2),\qquad V_i=V_{i-1}+\kappa wh_i^2/p_i,\\
 f_i&=\max_{0\le t\le B_i}\{2(h_iR_{i-1}+\kappa h_i^2\|\bar G_i\|)t-\kappa h_i^2t^2\}.
 \end{aligned}
\]
For $\rho_j=\rho_0 2^j$, $\rho_0>0$, take $\omega_0=1/2$ and $\omega_j=1/[2(|j|+1)(|j|+2)]$ for $j\ne0$. The last-iterate radius is the smaller of $D_0+\dist(o,x_i)$ and the positive root $R$ of
\[
 \sum_{j\in\mathbb Z}\frac{\omega_j}{(1+V_i/\rho_j)^{d/2}}
 \exp\!\left\{\frac{R^2}{2p_i(\rho_j+V_i)}-\frac{D_0^2}{2\rho_j}
 -\sum_{k=1}^i\frac{f_k}{2p_k(\rho_j+V_k)}\right\}=1/\alpha_I .
\]
At the PR center $z=z_n$ average over $b<i\le n$, $m=n-b>0$. Let $\psi$ solve
\[
 \sum_{j\ge0}\frac{\exp\{\psi^2/[2w(2^j+m)]\}}{(j+1)(j+2)(1+m2^{-j})^{d/2}}=1/\alpha_{\rm PR}.
\]
Use $q_i=x_{i-1}$ and $\bar G_i$ in the corrected gradients of Section~\ref{sec:pr}. With $h=1$ in \eqref{eq:taylor-allowance}, set
$g_N(z)=(\|\bar Y(z)\|+(\psi+\sum_{i=b+1}^n B_i)/m+e_z)/\sigma_{\min}(\overline{\mathcal T})$.
For a fit transported to $z$, replace $cI$ by the fit and $\delta$ by $e_a+L_H\dist(a,z)$. Use the smallest of $D_0+\dist(o,z)$, $R_n+\dist(x_n,z)$ and $\phi_z^{-1}(g_N(z))$. Omit the last term unless the denominator is certified positive.

\clearpage
\section{Study settings}\label{app:settings}

\paragraph{Regression.}
All two-dimensional losses averaged the data terms and added $\|x\|^2$. We took $o=0$, $D_0=1$ and $\mu=2$. The execution radius was two (eight for logistic regression with known $u$). Table~\ref{tab:regression-last} used $\ell=0,\ldots,75$ and 2,000 joint bootstrap resamples.

Least squares used rows $(1,0.5),(-0.5,1.5)$, responses $(0.9,-0.5)\pm(0.16,0.10)$ and half the squared residual. With known $u=v$, the random block gradient received independent $N(0,vI-dd^\top)$ noise, where $d$ is half the difference between the two block gradients.

Logistic regression used rows $5e_1,5e_2$ and Bernoulli means $0.8,0.2$. For $b=\lceil1/v\rceil$ labels per stratum the first weight was $(1+\sqrt{(b-1)(bv-1)})/b$, with the rest equal. We used $u=25v/16$ at known scale and $v=\sigma^2$ at unknown scale.

In Section~\ref{sec:unknown-exp} we used $L=6$ and $L_H=20$. The nine continuous models added
$\sigma(Z_1,\cos(x_2+\pi/4)Z_2+\sin(x_2+\pi/4)Z_3)$
to the population gradient. The independent standardized beta variables had shape pairs $(20,25),(20,25),(40,40)$. The Poisson model used a log link, rows $(0.45,0.2),(-0.15,0.5)$ and means $2,0.6$. The other seven losses were multinomial logistic, Cox, pseudo-Huber, smoothed quantile, smoothed hinge, Gaussian precision and smoothed spatial median. At 100, 500, 1,000 and 2,000 queries we used directional bounds at both centers and transfers from the mean query point. BR betting used projected iterates. The BR normal mixture used unprojected iterates and mixture parameter $G^4$.

For $d=3,4,8,16$ each added ridge coordinate had Hessian eigenvalue $2.9375$ and independent noise, Gaussian with variance $0.2$ at known scale or standardized $\mathrm{Beta}(20,25)$ times $0.2$ at unknown scale. For harmonic steps and $u=0.2$ our mean last-iterate radius divided by the BR mean at 2,000 queries was $0.695,0.725,0.794,0.852$, respectively.

\paragraph{Curved spaces.}
Section~\ref{sec:curved-study} used $\dist(o,\theta)=0.08$, $D_0=0.1$, $R_{\rm dom}=0.6$ and independent $N(0,0.01I)$ tangent noise at known scale. At unknown scale the spherical loss was $1.5\dist(x,\theta)^2$, with $\dist(o,\theta)=0.12$, execution radius $0.7$, isotropic tangent Gaussian errors and the schedules of Section~\ref{sec:unknown-exp}.

In Section~\ref{sec:spr-comparison}, $\dist(o,\theta)=0.04$, $D_0=0.05$, $R_{\rm dom}=0.2$, $L=500$ and $L_H=500\sin(0.25)$. On each of 300 paths, all methods used the same Gaussian errors with coordinate standard deviation $0.01$. With known $u=0.01^2$ we used $r_i=\min\{0.03,\sqrt{0.2\sqrt{w}/L_H}\}\lceil i/4\rceil^{-1/3}$, $\rho_0=D_0^2$ and $-40\le j\le40$. The fit used $\rho=wq_{\rm plan}/[2\{\log(1/\delta_k)+2\log9\}]$, with $q_{\rm plan}$ half the sum of planned squared probe distances in the epoch. At unknown scale we used $K=3$, $r_i=0.003\,2^{-k/4}$ in epoch $k$ and three scalar refinements at each refresh. Both methods refreshed at 500, 1,000, 2,000, 4,000 and 8,000 queries and at each epoch end.

\paragraph{Walking data.}
One pass through the archive can verify the moment bound for every query in a ball around $p$. Let $g_A=-\Log_p A$ and $\xi_A=g_A-\E g_A$, where the expectation gives each volunteer equal weight as in Section~\ref{sec:data}. For a radius $\rho$, define
\[
 b_A=\rho\{\dist(p,A)+\rho\}^2/6,\qquad
 s=(\E\|\xi_A\|^2)^{1/2}-(\E b_A^2)^{1/2}.
\]
If $s>0$ and $\E(\|\xi_A\|+b_A+\E b_A)^4\le3s^4$, Assumption~\ref{as:shape} holds with $K=3$ throughout $\overline B(p,\rho)$. Whenever a query fell outside the existing balls, we repeated the check with that query as the new center. Sampling could continue only if some trial radius satisfied both inequalities. Eight balls covered all query points.

With known $u$, we used the slope score alone ($\ell=0,\ldots,82$) and retained the balls from earlier inspections. At unknown scale, the scalar test used $d=6$, the dimension of the space of symmetric $3\times3$ matrices. We used both centers to refine the common noise bound up to twelve times.

\end{document}